\documentclass{article}

\usepackage{microtype}
\usepackage{graphicx}
\usepackage{subcaption}
\usepackage{booktabs}
\usepackage{hyperref}

\usepackage[preprint]{icml2027}

 \usepackage{enumitem}
\usepackage{amsmath}
\usepackage{amssymb}
\usepackage{mathtools}
\usepackage{amsthm}
\usepackage{xcolor}
\usepackage{colortbl}
\definecolor{snHeader}{HTML}{E7EEF6}
\definecolor{snBand}{HTML}{F3F6FA}
\definecolor{snFocus}{HTML}{DDF2EA}
\definecolor{snSuccess}{HTML}{E1F2EC}
\definecolor{snBudget}{HTML}{F9EBD9}
\definecolor{snInk}{HTML}{135C52}
\newcommand{\snTablePad}[1]{%
  \setlength{\tabcolsep}{\dimexpr\tabcolsep*(#1-1)/#1\relax}}

\usepackage{multirow}
\usepackage{algorithm}
\usepackage{algorithmic}
\usepackage[capitalize,noabbrev]{cleveref}
\usepackage[textsize=tiny]{todonotes}

\newcommand{\Dmode}{\textsc{Delib}}
\newcommand{\Hmode}{\textsc{Habit}}

\icmltitlerunning{Second Nature: Consolidating Experience and Reasoning into the Habits of a Robot-Use Agent}

\usepackage{etoolbox}
\makeatletter
\patchcmd{\printAffiliationsAndNotice}
  {\ifdefined\icmlcorrespondingauthor@text
     { }Correspondence to: \icmlcorrespondingauthor@text.
   \else
     {\bf AUTHORERR: Missing \textbackslash{}icmlcorrespondingauthor.}
   \fi}
  {}{}{\PackageWarning{paper}{ICML footnote patch failed}}
\makeatother

\begin{document}

\twocolumn[
  \icmltitle{Second Nature: Consolidating Experience and Reasoning into the Habits of a Robot-Use Agent}

  \icmlsetsymbol{equal}{*}
  \icmlsetsymbol{corresp}{\ensuremath{\dagger}}

  \begin{icmlauthorlist}
    \icmlauthor{Lijie Wang}{zju,agibot,equal}
    \icmlauthor{Yiming Wang}{thu,equal}
    \icmlauthor{Xiaoyu Wang}{agibot,tju,equal}
    \icmlauthor{Zheng Lu}{pku,equal}
    \icmlauthor{Zhengbo Zhang}{agibot,ia}
    \icmlauthor{Yi Xiong}{agibot,thu}
    \icmlauthor{Yizhou Hong}{buaa}
    \icmlauthor{Chenqing Wang}{thu}
    \icmlauthor{Fan Yang}{agibot,corresp}
    \icmlauthor{Wei Shan}{agibot,corresp}
  \end{icmlauthorlist}

  \icmlaffiliation{zju}{Zhejiang University}
  \icmlaffiliation{thu}{Tsinghua University}
  \icmlaffiliation{tju}{Tongji University}
  \icmlaffiliation{pku}{Peking University}
  \icmlaffiliation{buaa}{Beihang University}
  \icmlaffiliation{ia}{Institute of Automation, Chinese Academy of Sciences}
  \icmlaffiliation{agibot}{AgiBot}

  \icmlkeywords{robot-use agents, reasoning, distillation, manipulation}

  \vskip 0.3in
]

\printAffiliationsAndNotice{%
  \textsuperscript{*}Equal contribution.\quad
  \textsuperscript{\ensuremath{\dagger}}Corresponding authors.\\%
  Contact: Lijie Wang
  \href{mailto:lijiewang@zju.edu.cn}{\texttt{lijiewang@zju.edu.cn}}.\\%
}

\begin{abstract}
Explicit reasoning helps robot-use agents adapt to new instructions, but reasoning before every action makes even familiar tasks slow. 
We introduce \emph{Second Nature}, a framework that combines two modes of robotic control in a single model. The agent practices in thinking mode, reasoning through each action, and consolidates its own successful experience into a fast habitual mode that acts without explicit reasoning. 
At deployment, the agent acts in habitual mode and switches to deliberate mode when a behavioral monitor detects signs of failure. Successful episodes, including those rescued by deliberation, feed the next round of consolidation so the agent can learn to handle similar situations by habit.
On familiar LIBERO tasks, the habitual mode achieves 84.7\% success (vs.\ 83.7\% with full reasoning) and a $15\times$ speedup in median episode time.
We find that the same practice that makes a skill second nature can also make it harder to set aside when goals change. This suggests that a central role of deliberation is to recognize when a familiar situation calls for a different response. Our code will be opensourced at \url{https://github.com/NorwegianSmokedSalmon/Second-Nature}.
\end{abstract}

\section{Introduction}
\label{sec:intro}
\begin{figure}[!t]
  \centering
  \includegraphics[width=0.92\linewidth]{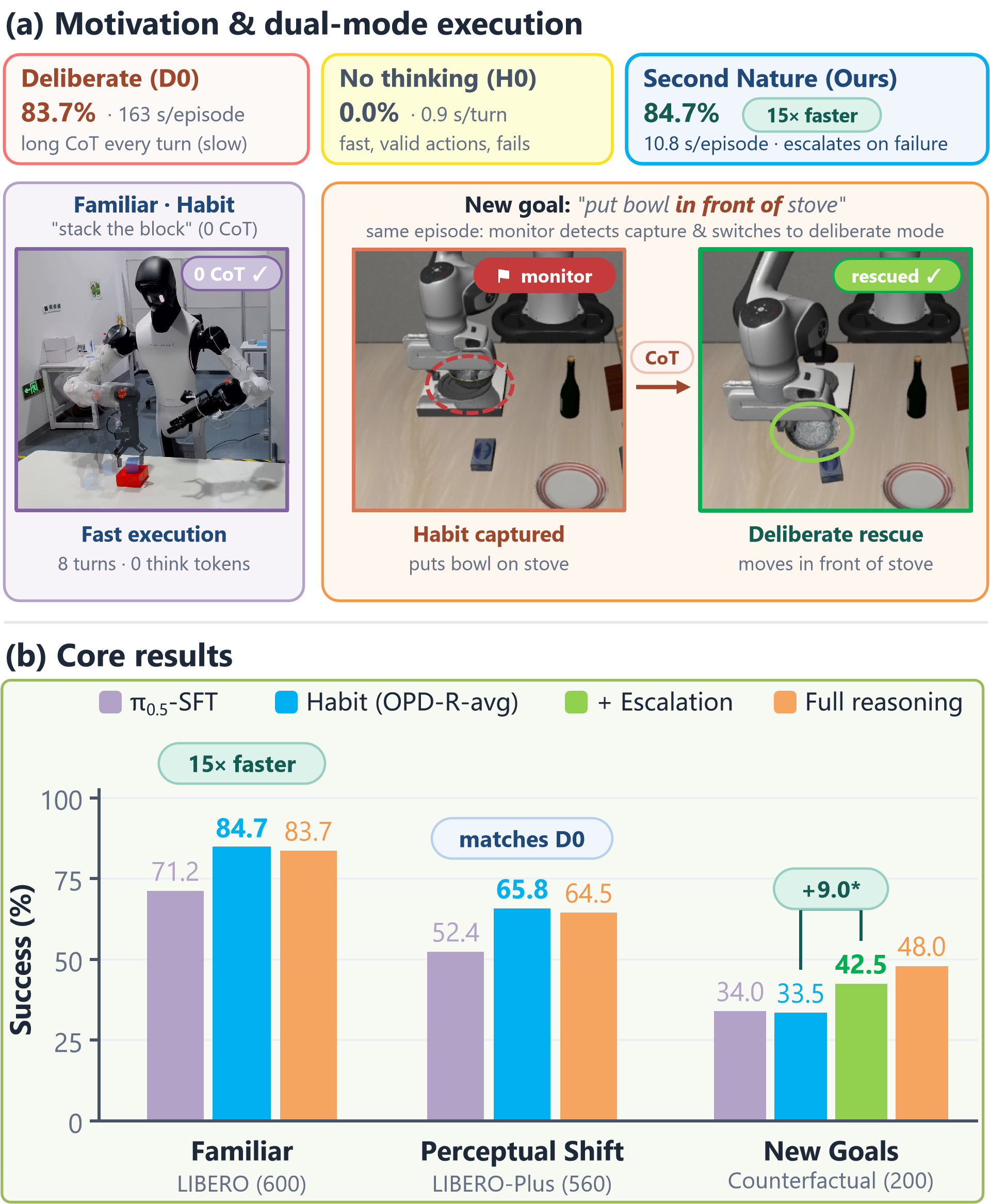}
  \caption{\textbf{Motivation and core results.} (a)~Second Nature acts rapidly by habit (0 CoT) on familiar tasks and escalates to deliberation upon failure (rescuing a captured bowl).
  (b)~Consolidated habits (\textsc{OPD-R-avg}) match full reasoning on familiar tasks ($15\times$ faster) and perceptual shifts, outperform $\pi_{0.5}$-SFT, and gain $+9.0$ ($^*$: Holm
  $p<0.05$) via escalation on new goals.}
  \label{fig:teaser}
\end{figure}

A robot-use agent (RUA) is a general-purpose AI agent that operates a robot through a software interface, much as a computer-use agent (CUA) operates a computer~\cite{isola2026rua}. Building on the Code-as-Policy (CaP) paradigm~\cite{codeaspolicy}, recent RUAs interact
with robots by generating executable code
that orchestrates perception and manipulation
primitives through external harnesses~\cite{captain,fastrua,Harnessvla}.
Recent advances have further enabled native
robot control, where agents directly generate
end-effector commands from visual observations,
robot states, and language instructions~\cite{pear,neso,spar}.
Through reinforcement learning in simulation,
reasoning-based RUAs have demonstrated remarkable
generalization to novel instructions, unseen
embodiments, and real-world environments without
expert demonstrations.

We argue that a key bottleneck in deploying
reasoning-based RUAs is their reliance on explicit
chain-of-thought (CoT) reasoning at every decision
step.
Long reasoning traces incur severe latency, while reducing reasoning effort sharply degrades performance~\cite{spar}.
In PEAR's released agent~\cite{pear}, full reasoning takes tens of seconds per turn and minutes per episode on an H200 GPU; disabling reasoning achieves sub-second valid actions but nearly zero success, and low-effort reasoning remains neither fast nor reliable (\cref{tab:modes}).

Since test-time reductions fail, eliminating this latency requires training---yet existing remedies trade away what makes RUAs useful.
Distilling rollouts into a smaller student speeds up trained tasks but loses generality~\cite{neso}, while pre-training an agent to act without reasoning relies on massive real-robot
corpora~\cite{spar} unavailable when a deployed agent meets a new task.

Humans resolve the same trade-off by practice. A novice reasons through each step; with practice, the skill becomes automatic and fast~\cite{fitts1967human,anderson1982acquisition}, and deliberation returns only when the habit fails~\cite{kahneman2011thinking}. We ask whether an RUA can do the same with its own weights: \emph{can an agent make its reasoning second nature, and think only when its habits fail?}

We propose \textbf{Second Nature} (\cref{fig:overview}). One base model runs in two modes: the deliberate mode is the original agent with full reasoning, and the habitual mode adds a low-rank adapter and acts without reasoning. Successful practice in the deliberate mode is consolidated into the habitual mode, first by supervised training on whole trajectories and then by on-policy distillation. At deployment the habit acts; when its behavior shows that it is failing, the adapter is switched off so the deliberate mode can take over, and the resulting successes can be consolidated back into the habit.

Across simulation and real-robot experiments, we uncover three core findings:
\textbf{(1)}~self-consolidated habits match full deliberation on familiar tasks (84.7\% vs.\ 83.7\%, $15\times$ faster) and perceptual shifts without reasoning tokens, outperforming a
VLA fine-tuned on the same trajectories (\cref{fig:teaser});
\textbf{(2)}~behavioral monitoring pays off where deliberation leads widely, while stronger habits---like VLAs---suffer more \emph{capture errors} under new goals; and
\textbf{(3)}~practice steadily turns deliberation into habit across tasks and embodiments, including via reconsolidating rescued episodes.

In summary, our contributions are threefold:
\begin{itemize}[leftmargin=1.2em, topsep=3pt, itemsep=2pt, parsep=0pt]
  \item We propose \emph{Second Nature}, a single-model dual-mode RUA that keeps the base weights frozen for thinking and consolidates self-practice into a zero-reasoning habit via trajectory SFT and multi-trace on-policy distillation.
  \item We design a parameter-free proprioceptive monitor and selective escalation policy that switch off the adapter upon behavioral failure, closing the loop through continual reconsolidation of rescued episodes.
  \item We evaluate systematically across simulation and on real robots, comparing against fine-tuned VLAs, quantifying when escalation pays off, and exposing capture errors and the recovery--prevention tension in continual practice.
\end{itemize}

\section{Related Work}
\label{sec:related}
\textbf{Robot-use agents and fast robot policies.} PEAR~\cite{pear} and the concurrent Neso~\cite{neso} train open vision-language models with reinforcement learning in simulation to output end-effector actions after reasoning; OpenRUA and JustRUA drive robots with off-the-shelf agents~\cite{openrua,justrua}. Reasoning VLAs drop their reasoning at test time or compress it into latent tokens~\cite{ecotlite,fastthinkact}; hierarchical systems pair a slow planner with a fast policy~\cite{shi2025hirobot}, and HERO~\cite{hero} consolidates trajectories bootstrapped by a reasoning model into a separate visuomotor policy. After large-scale embodied pre-training, the non-thinking mode of the concurrent SPAR~\cite{spar} matches its thinking mode; it serves both modes from one model but picks one per deployment. Fast-RUA~\cite{fastrua} post-trains an RUA to reason briefly and act through code, supervised by a stronger model, with no fallback to long reasoning; Unified-RUA~\cite{unifiedrua} learns from demonstrations when to think briefly before acting; Robota-RSI~\cite{robotarsi} consolidates recurring tool calls into harness skills with the weights fixed; and in-context experience memories~\cite{physmem,pragmatist,roboharn,simplevo,wicl} improve an agent without making it faster.

\textbf{Distilling reasoning.} System~2 distillation fine-tunes a model on its own filtered reasoning outputs with the reasoning removed~\cite{yu2024system2}, and bootstrapping methods train on self-generated successes~\cite{zelikman2022star,yuan2023rft}; expert iteration alternates a slow planner with a fast policy that imitates it~\cite{anthony2017exit}. On-policy distillation trains the student on its own samples, scored by the teacher token by token~\cite{agarwal2024onpolicy,thinkopd,gopd}, and is reported to forget less than supervised training~\cite{shenfeld2026selfdistill}; DAgger~\cite{ross2011dagger} labels the states a learner visits.

\section{Method}
\label{sec:method}
\begin{figure*}[t]
  \centering
  \includegraphics[width=\textwidth]{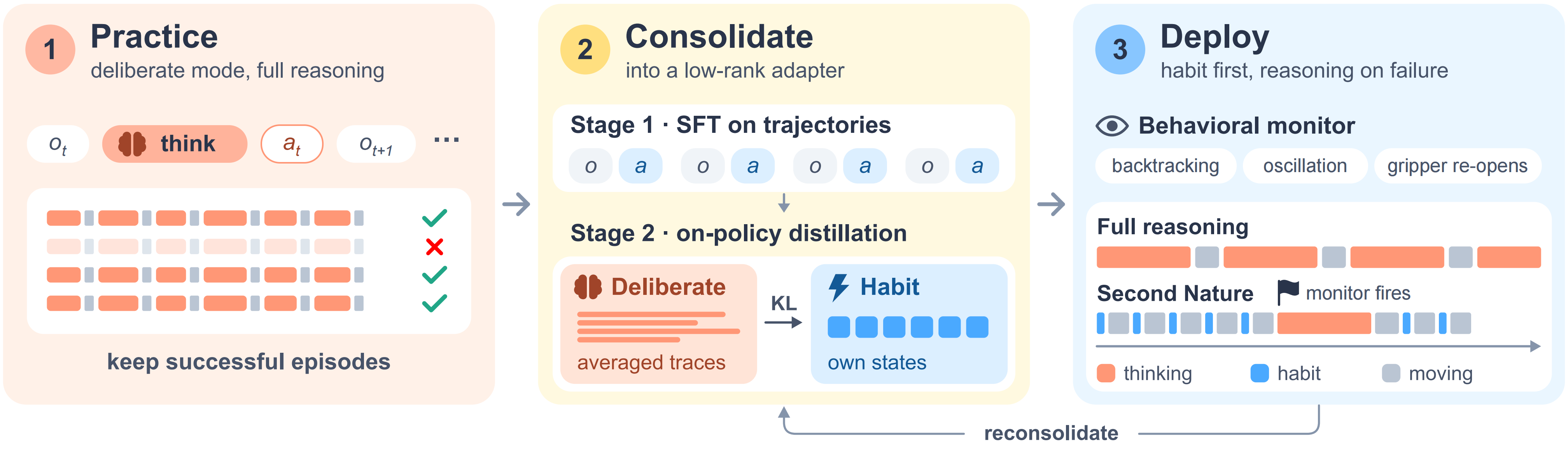}
  \caption{\textbf{Second Nature.}
  A single model operates in two modes.
  (1)~The agent practices through deliberation.
  (2)~Successful trajectories are consolidated
  into habits that require no reasoning tokens by supervised training and on-policy distillation.
  (3)~At deployment, a behavioral monitor triggers
  deliberation when needed, and successful
  recoveries are consolidated back into habits.}
  \label{fig:overview}
\end{figure*}
\subsection{Problem Formulation and Overview}

Given a language instruction $g$, a robot-use agent must complete a task within $T$ turns. At turn $t$, the observation $o_t$ consists of camera images and the robot state. Conditioned on $g$, $o_t$, and the history of observations, actions, and reasoning, the base agent generates a reasoning trace $r_t$ followed by an action $a_t$ specifying an end-effector displacement and a gripper command. Generating $r_t$ can require thousands of tokens, whereas $a_t$ typically takes only a few tokens. Our goal is to use the agent's own experience to reduce the cost of repeated deliberation while preserving task success.

\textbf{Second Nature} (\cref{fig:overview}) combines deliberate and habitual control in one model (\cref{sec:modes}): \emph{\textbf{within an episode}}, the habit acts until a behavioral monitor triggers deliberate recovery (\cref{sec:escalation}); \emph{\textbf{across episodes}}, successful trajectories---including rescued ones---are consolidated into habits (\cref{sec:consolidation,sec:loop}).

\subsection{One Model, Two Modes}
\label{sec:modes}

To learn fast habits without compromising original reasoning, we instantiate two control modes in one model sharing a frozen backbone $\theta_0$.

The deliberate mode \Dmode{} retains the original agent
and generates an explicit reasoning trace before each
action. The habitual mode \Hmode{} activates a trainable
low-rank adapter $\phi$~\cite{hu2022lora} and directly
predicts actions without generating additional reasoning
tokens. Given the shared interaction history
$h_t=(g,o_{\leq t},a_{<t},r_{<t})$, the two modes
operate as follows:
\begin{equation}
\begin{aligned}
\Dmode:\quad
&r_t \sim p_{\theta_0}(\cdot \mid h_t), ~~ a_t \sim p_{\theta_0}(\cdot \mid h_t,r_t), \\
\Hmode:\quad
&r_t = \emptyset, ~~a_t \sim p_{\theta_0+\Delta\theta_\phi}
(\cdot \mid h_t),
\end{aligned}
\end{equation}
where $\Delta\theta_\phi$ is the weight update
induced by the adapter.

\textbf{Shared interaction history.}
Both modes operate on the same system prompt and episode interaction history (observations, executed actions, and any prior \Dmode{} reasoning traces). Retaining \Dmode{}'s reasoning traces in the shared context preserves chain-of-thought continuity across multi-turn or re-triggered deliberation interventions, while \Hmode{} continues from the same observation--action trajectory without generating new reasoning tokens.

By restricting consolidation to the adapter, we preserve
the original reasoning policy independently of habit
learning. This separation is particularly important for
generalization, as enabling the learned adapter during
deliberation shortens reasoning traces and degrades
performance on tasks outside the consolidation
distribution (\cref{sec:delib}).

\subsection{Consolidating Reasoning into Habits}
\label{sec:consolidation}

We consolidate reasoning into habits through two
complementary stages: supervised fine-tuning on
successful trajectories and multi-trace on-policy
distillation.

\textbf{Stage 1: Learning from successful trajectories.}
We collect successful episodes $\mathcal{S}$ by
rolling out \Dmode{} on practice initial states.
For each trajectory $\tau \in \mathcal{S}$, we remove
all reasoning traces while retaining the instruction,
observations, and executed actions. This yields a
reasoning-free context
$\tilde{h}_t=(g,o_{\leq t},a_{<t})$
at each turn $t$. We train the habitual policy
$\pi_\phi$ through supervised fine-tuning (SFT),
applying the loss exclusively to action tokens:
\begin{equation}
\mathcal{L}_{\mathrm{SFT}}(\phi)
=
-\mathbb{E}_{\tau \sim \mathcal{S}}
\sum_{t,i}
\log \pi_\phi
(a_{t,i} \mid \tilde{h}_t,a_{t,<i}),
\label{eq:sft}
\end{equation}
where $a_{t,i}$ denotes the $i$-th token of action
$a_t$. The reasoning block is left empty during training and at inference.
We denote the resulting habitual policy by E1.

\textbf{Stage 2: Multi-trace on-policy distillation.}
To mitigate distribution shift, we collect closed-loop
rollouts of E1 on practice initial states and perform
on-policy distillation at the visited states, with
\Dmode{} as the teacher and \Hmode{} as the
student~\cite{ross2011dagger,agarwal2024onpolicy}.

At each collected state, the habitual policy samples
an action $a \sim \pi_\phi(\cdot \mid \tilde{h})$.
To reduce the dependence on any single reasoning
trace, we sample $K$ reasoning traces
$\{r_k\}_{k=1}^{K}$ from \Dmode{} conditioned
on its own history $h^{T}$. For each
student-generated action prefix $a_{<i}$, we average
the teacher's next-token distributions across
the $K$ reasoning traces:
\begin{equation}
\bar{p}_{T,i}
=
\frac{1}{K}\sum_{k=1}^{K}
p_{\theta_0}
(\cdot \mid h^{T},r_k,a_{<i}).
\label{eq:teacher_avg}
\end{equation}
Let $\pi_{\phi,i} =
\pi_\phi(\cdot \mid \tilde{h},a_{<i})$
denote the habitual policy's next-token distribution.
We minimize the token-level reverse KL divergence
to the aggregated teacher distribution:
\begin{equation}
\mathcal{L}_{\mathrm{OPD}}(\phi)
=
\mathbb{E}_{a \sim \pi_\phi}
\sum_i
D_{\mathrm{KL}}
\left(
\pi_{\phi,i}
\,\|\, \bar{p}_{T,i}
\right).
\label{eq:opd}
\end{equation}
\textbf{Joint training objective.}
To preserve the temporal coherence learned in Stage~1,
we replay successful trajectories during distillation.
The final objective is
\begin{equation}
\mathcal{L}(\phi)
=
\mathcal{L}_{\mathrm{OPD}}(\phi)
+
\lambda \mathcal{L}_{\mathrm{SFT}}(\phi),
\label{eq:stage2}
\end{equation}
where $\lambda$ balances distillation and trajectory
replay. We set $K=4$ and $\lambda=1$ by default
(OPD-R-avg) and evaluate alternative configurations
in \cref{sec:consolidate}.

\subsection{Behavior-Triggered Deliberation}
\label{sec:escalation}

At deployment, the agent operates in \Hmode{} and switches to \Dmode{} when
its execution exhibits signs of failure.

\textbf{Behavioral monitor.}
We introduce a lightweight monitor $M$ that tracks
three behavioral signals from end-effector positions
and gripper widths: \emph{backtracking} to previously
visited positions, \emph{oscillation} along individual
motion axes, and \emph{gripper reopening} after a grasp.
The monitor triggers when any signal reaches its
predefined threshold. We calibrate these thresholds
on practice rollouts of E1 and keep them fixed across
habitual policies (\cref{app:triggers}), requiring
neither model probabilities nor an additional
learned predictor.

\textbf{Escalation policies.}
When the monitor triggers, the agent disables the
adapter and resumes \Dmode{} for a specified number
of turns. Upon returning to \Hmode{}, the behavioral
counters are reset, while the interaction history,
including reasoning traces generated during
deliberation, is retained.

We parameterize the intervention duration by a
schedule $\mathbf{W}=(W_1,\ldots,W_J)$, where $W_j$
specifies the number of deliberate turns following
the $j$-th trigger. We consider two policies selected
on the development split:
\begin{equation}
\begin{aligned}
\mathbf{W}_{\mathrm{eco}} &= (1,1,1),~
\mathbf{W}_{\mathrm{per}} = (3,\infty).
\end{aligned}
\label{eq:schedule}
\end{equation}
The \emph{Economy} policy permits up to three
single-turn interventions per episode. The
\emph{Persistent} policy allocates three deliberate
turns at the first trigger and delegates the
remainder of the episode to \Dmode{} at the second.
The deployment procedure is summarized in
\cref{alg:deploy}.

\begin{algorithm}[t]
\caption{Behavior-Triggered Deliberation}
\label{alg:deploy}
\begin{algorithmic}[1]
\STATE \textbf{Input:} Instruction $g$, base weights
$\theta_0$, adapter $\phi$, monitor $M$, schedule $\mathbf{W}$
\STATE $h \leftarrow (g,o_1)$; reset $M$
\STATE $(j,k) \leftarrow (0,0)$ \hfill
{\scriptsize\textit{// $j$: interventions, $k$: deliberate turns left}}
\WHILE{the episode is not over}
    \IF{$k>0$}
        \STATE $(r,a)\leftarrow
        \text{\Dmode{}}(\theta_0,h)$
        \STATE Execute $a$ and update $h$ with $r,a,o'$
        \STATE $k\leftarrow k-1$
        \STATE \textbf{if} $k=0$ \textbf{then} reset $M$
    \ELSE
        \STATE $a\leftarrow
        \text{\Hmode{}}(\theta_0+\Delta\theta_\phi,h)$
        \STATE Execute $a$ and update $h$ with $a,o'$
        \STATE Update $M$ from the robot state
        \IF{$M$ triggers \AND $j<|\mathbf{W}|$}
            \STATE $(j,k)\leftarrow(j+1,W_{j+1})$
        \ENDIF
    \ENDIF
\ENDWHILE
\end{algorithmic}
\end{algorithm}

\textbf{Expected gain from escalation.}
Let $F$ denote the event that the monitor triggers
at least once during an episode, and let $s_F$
and $n_F$ denote the interaction state and the
remaining turn budget at the first trigger.
We define $q_X(s,n)$ as the probability of task
success under policy $X$ from state $s$ with $n$
turns remaining. Since escalation and habitual
execution coincide before the first intervention,
the expected improvement in success rate is
\begin{equation}
\begin{aligned}
\Delta = \Pr(F)\,\mathbb{E}\big[
& q_{\mathrm{esc}}(s_F,n_F) 
- q_{\mathrm{hab}}(s_F,n_F)
\mid F \big].
\end{aligned}
\label{eq:gain}
\end{equation}
This decomposition highlights that accurate failure
detection alone does not guarantee effective
intervention. The gain from escalation depends on
whether deliberation can outperform continued
habitual execution from the intervention state
within the remaining turn budget.

\subsection{Learning from Deployment}
\label{sec:loop}

On new tasks or embodiments, the agent collects
successful trajectories through \Dmode{} alone or
habitual execution with escalation. Following Stage~1
of \cref{sec:consolidation}, we remove reasoning traces
and use executed actions from both modes as supervision,
including habitual actions preceding intervention.
We train a new adapter on these trajectories, replaying
previous practice data where applicable to mitigate
forgetting (\cref{app:training}). This closes the
learning loop, allowing behaviors that previously
required deliberation to become habitual.

\section{Experiments}
\label{sec:exp}
\subsection{Experimental Setup}
\label{sec:setup}

\textbf{Agent and baselines.}
We use Qwen3.8-27B-PEAR~\cite{pear}, trained
via reinforcement learning on four LIBERO suites
and two RoboDojo tasks~\cite{robodojo}.
We evaluate four inference modes of the base agent:
full reasoning (D0), full reasoning without prior
reasoning traces (D0$^{-}$), low-effort reasoning
(L0), and no reasoning (H0).
We also fine-tune $\pi_{0.5}$~\cite{pi05} on the
same successful trajectories used to train E1.

\textbf{Benchmarks.}
On LIBERO-Spatial, Object, and Goal~\cite{liu2023libero},
we split each task into practice (trials 0--19),
development (20--24), and evaluation (25--34)
sets, yielding 600 held-out episodes across two seeds.
We further evaluate tasks seen during base training
but excluded from initial consolidation (LIBERO-Long
and RoboDojo), as well as distribution shifts
in LIBERO-Plus~\cite{fei2025liberoplus} and
LIBERO-Pro~\cite{liberopro}.
To evaluate goal generalization, we construct
\emph{Counterfactual Goals} (CF-Goals), a benchmark
of ten novel goals that recombine familiar objects
and destinations in the LIBERO-Goal scene
(\cref{tab:tiers}).

\textbf{Evaluation protocol.}
We report task success, reasoning tokens per episode,
and single-session latency. On matched initial states,
we average three runs for each habit and use one run
for D0 and each escalation policy.
All design choices are fixed using practice or
development data. We report bootstrap 95\% confidence
intervals and Holm-adjusted $p$-values for multiple
comparisons (\cref{app:protocol}).

\subsection{Effectiveness of Habit Consolidation}
\label{sec:consolidate}

\textbf{The cost of explicit reasoning.}
We evaluate the four inference modes on
LIBERO-Plus (759 episodes) and LIBERO-Long
(500 episodes), reporting median per-turn
latency in a single session (\cref{tab:modes}).
Disabling reasoning reduces latency from
16.8\,s to 0.93\,s but nearly eliminates
task success. Even with low reasoning effort,
L0 generates roughly 1{,}000 tokens per turn
while solving only 0.6\% of LIBERO-Long episodes.
Removing prior reasoning traces reduces success
on LIBERO-Long from 47.6\% to 6.2\%, suggesting
that explicit reasoning also supports coordination
across turns.

\begin{table}[t]
\centering
\caption{Success and inference cost across reasoning modes. Bold: best; underline: second.}
\label{tab:modes}
\footnotesize
\setlength{\tabcolsep}{5pt}
\snTablePad{5}
\begin{tabular}{lcccc}
\toprule
 & \multicolumn{2}{c}{Success (\%) $\uparrow$}
 & \multicolumn{2}{c}{Cost per Turn $\downarrow$} \\
\cmidrule(lr){2-3}
\cmidrule(lr){4-5}
Mode & Plus & Long & Tokens & Time (s) \\
\midrule
D0 (xhigh)
& \cellcolor{snSuccess}\textbf{44.7}
& \cellcolor{snSuccess}\textbf{47.6}
& 3.3k & 16.8 \\
D0$^{-}$ (no history)
& \underline{19.5} & \underline{6.2} & 9.8k & 100.0 \\
L0 (low effort)
& 11.6 & 0.6 & \underline{953} & \underline{7.3} \\
H0 (no thinking)
& 0.8 & 0.0
& \cellcolor{snBudget}\textbf{92}
& \cellcolor{snBudget}\textbf{0.93} \\
\bottomrule
\end{tabular}
\end{table}

\textbf{Main results.}
We train E1 on 383 successful D0 trajectories (3{,}772 turns) and refine it with multi-trace distillation (OPD-R-avg, $K{=}4$). See \cref{app:stage1} for
alternative supervision strategies. \Cref{tab:consolidate} reports the main evaluation, which uses different episode sets from the diagnostic on Plus and Long. On held-out LIBERO, success rises from 0.0\% for H0 to 78.3\% for E1 and 84.7\% for OPD-R-avg, even higher than 83.7\% for D0. On LIBERO-Plus, OPD-R-avg reaches 65.8\% against D0's 64.5\%. The paired gains over E1 are significant on both benchmarks (Holm $p<10^{-4}$). In a separate timing study on 30 held-out episodes per mode, median episode time falls from 162.9\,s for D0 to 10.8\,s for habitual execution, a $15\times$ speedup.

\begin{table*}[t]
\centering
\caption{Success rates (\%) across consolidation strategies.
$\Delta$D0 denotes the paired difference from D0 in
percentage points with 95\% confidence intervals.
Episode counts are shown in parentheses. Bold indicates the best result, \underline{Underline} the second.}
\label{tab:consolidate}
\footnotesize
\setlength{\tabcolsep}{3.2pt}
\snTablePad{9}
\resizebox{\ifdim\width>\linewidth\linewidth\else\width\fi}{!}{%
\begin{tabular}{llccccccc}
\toprule
 & &
\multicolumn{2}{c}{Held-out LIBERO (600)} &
\multicolumn{2}{c}{LIBERO-Plus (560)} &
Pro & Long & CF-Goals \\
\cmidrule(lr){3-4}
\cmidrule(lr){5-6}
Model & Configuration
& Success & $\Delta$D0
& Success & $\Delta$D0
& (300) & (100) & (200) \\
\midrule

D0 & Full reasoning
& \underline{83.7} & --
& \underline{64.5} & --
& \textbf{62.7} & \textbf{51.0} & \textbf{48.0} \\

\midrule

$\pi_{0.5}$-SFT & VLA trained on E1's data
& 71.2 & $-12.4$ {\scriptsize $[-15.4,-9.4]$}
& 52.4 & $-12.1$ {\scriptsize $[-16.2,-8.0]$}
& 25.2 & 0.0
& 34.0 \\

\midrule

E1 & SFT on successful trajectories
& 78.3 & $-5.3$ {\scriptsize $[-7.4,-3.3]$}
& 57.7 & $-6.7$ {\scriptsize $[-9.9,-3.6]$}
& 41.8 & 3.3 & 29.3 \\

SFT+ & E1 + 300 additional SFT steps (replay only)
& 79.4 & $-4.3$ {\scriptsize $[-6.4,-2.2]$}
& 57.9 & $-6.6$ {\scriptsize $[-9.8,-3.5]$}
& 44.6 & 5.3 & 28.5 \\

On-policy SFT & E1 + on-policy hard-label CE + replay
& 82.2 & $-1.5$ {\scriptsize $[-3.4,0.4]$}
& 63.0 & $-1.4$ {\scriptsize $[-4.3,1.4]$}
& 48.0 & \underline{15.3} & \underline{34.7} \\

OPD-F & E1 + forward-KL distillation + replay
& 81.1 & $-2.6$ {\scriptsize $[-4.5,-0.6]$}
& 62.0 & $-2.5$ {\scriptsize $[-5.4,0.3]$}
& 48.9 & 9.3 & 31.0 \\

\rowcolor{snFocus}
\textcolor{snInk}{\textbf{OPD-R-avg}}
& E1 + reverse-KL distillation ($K{=}4$) + replay
& \textcolor{snInk}{\textbf{84.7}}
& $+1.0$ {\scriptsize $[-0.7,2.8]$}
& \textcolor{snInk}{\textbf{65.8}}
& $+1.4$ {\scriptsize $[-1.4,4.1]$}
& \textcolor{snInk}{\underline{51.1}}
& \textcolor{snInk}{10.3}
& \textcolor{snInk}{33.5} \\

OPD-R-avg (no replay) & Reverse-KL ($K{=}4$) without replay
& 83.3 & $-0.4$ {\scriptsize $[-2.4,1.6]$}
& 64.0 & $-0.5$ {\scriptsize $[-3.5,2.5]$}
& 48.4 & 5.3 & 34.5 \\

OPD-R-avg$^*$ & Additional no-op penalty
& 83.3 & $-0.4$ {\scriptsize $[-2.3,1.4]$}
& 63.4 & $-1.1$ {\scriptsize $[-4.0,2.0]$}
& 45.0 & 3.3 & 33.0 \\

\bottomrule
\end{tabular}%
}
\end{table*}

\textbf{Transfer Analysis.}
While habit modes remain competitive
under the perturbations of LIBERO-Plus, the gains extend to LIBERO-Pro, where OPD-R-avg improves over E1 by 9.3 points, but a gap of 11.6 points to D0 remains. The gap widens to 40.7 points on LIBERO-Long. On counterfactual goals, OPD-R-avg reaches 33.5\% against 48.0\% for D0. These findings highlight the importance of
retaining deliberative capabilities for tasks
involving structural changes or extended
planning horizons.

\textbf{VLA comparison.}
We fine-tune $\pi_{0.5}$ on the same data for E1.
E1 outperforms
$\pi_{0.5}$-SFT on held-out LIBERO, LIBERO-Plus,
LIBERO-Pro, and LIBERO-Long.
Distillation further widens these
gaps, with OPD-R-avg achieving gains of 13.5,
13.4, 25.9, and 10.3 percentage points,
respectively.
The advantage is particularly pronounced under
swapped object positions and changed tasks in
LIBERO-Pro (43.0\% vs.\ 9.7\%).
These results suggest that habits consolidated
from a reasoning agent exhibit greater robustness
to environmental perturbations and stronger
generalization to task variations.
On CF-Goals, the two policies perform comparably
(33.5\% vs.\ 34.0\%).
We additionally report results for the official
$\pi_{0.5}$ LIBERO checkpoint in \cref{tab:pro}.


\textbf{Ablation results.}
Over 300 steps from E1 under the same dev-set selection rule (\cref{tab:consolidate}), OPD-R-avg outperforms continued SFT+ (+5.3--8.0 points on held-out LIBERO, Plus, and Pro) and forward-KL OPD-F across all five benchmarks.
Both loss terms matter: removing Stage-1 replay drops success by 1.4--5.0 points on four benchmarks (unadjusted permutation $p<0.04$; exact sign-test $p=0.06$ on Pro and Long) and worsens stalling on Long (62.3\% to 84.0\% episodes with $\ge 5$ consecutive no-ops).
Replacing reverse-KL with hard-label cross-entropy on the same on-policy states (On-policy SFT) eliminates consecutive stalling (0/5{,}280 episodes; Long 15.3\%), showing that no-op collapse stems from mode-seeking reverse-KL rather than on-policy coverage, yet still trails OPD-R-avg
by 2.5--3.1 points on held-out LIBERO, Plus, and Pro (Holm $p=0.002$ on Plus).
Adding an explicit no-op penalty (OPD-R-avg$^*$) cuts failed-episode no-op turns (81.1\% to 27.6\%) but hurts success everywhere, whereas multi-trace averaging prevents the invalid actions seen in single-trace distillation (\cref{app:opd}).
Finally, on the smaller tool-calling Neso-4B~\cite{neso}, Stage-1 lifts strict zero-reasoning from 0.0\% to 80.0\% (vs.\ 71.0\% full reasoning; $2.0\times$ faster model time, $5.5\times$ decode), while Stage-2 regresses toward the weaker teacher (69.0\%), confirming that on-policy
distillation helps when deliberation leads Stage-1 (\cref{app:neso}).

\subsection{When Does Deliberation Help?}
\label{sec:think}

\textbf{Failure detection.}
\label{sec:detect}
We evaluate five triggering strategies by
offline replay of three E1 runs on 600 held-out
LIBERO episodes (\cref{tab:triggers}).
We measure recall on the 151 episodes where E1
fails but D0 succeeds, the false positive rate
(FPR) on E1's 1{,}410 successful episodes, and
detection delay as the median number of turns
between the first sign of failure and the trigger.
We compare our behavioral monitor against
zero-action detection (Stall), action confidence,
a learned disagreement classifier, and a fixed
timeout at turn 11.
Our monitor achieves 92.7\% recall with a 7.6\%
FPR, outperforming both confidence-based and
learned triggers on all three metrics.
While the timeout achieves slightly higher recall,
our monitor detects failures four turns earlier
with fewer false positives, leaving more time
for deliberation to recover.
Across four benchmarks, episodes that remain
unflagged achieve 94--100\% success (\cref{app:triggers}).

\begin{table}[t]
\centering
\caption{Offline failure detection on held-out LIBERO. Bold: best; underline: second.}
\label{tab:triggers}
\footnotesize
\setlength{\tabcolsep}{3.5pt}
\snTablePad{4}
\begin{tabular}{lccc}
\toprule
Trigger & Recall (\%) $\uparrow$ & FPR (\%) $\downarrow$ & Delay $\downarrow$ \\
\midrule
Stall & 2.0 & \textbf{0.1} & 7 \\
Confidence & 77.5 & 10.3 & \underline{4} \\
Learned disagreement & 74.2 & 11.6 & \underline{4} \\
Timeout & \textbf{96.0} & 9.2 & 7 \\
\rowcolor{snFocus}
\textcolor{snInk}{\textbf{Behavioral monitor (ours)}}
& \textcolor{snInk}{\underline{92.7}} &\textcolor{snInk}{\underline{7.6}}
& \textcolor{snInk}{{\textbf{3}}} \\
\bottomrule
\end{tabular}
\end{table}

\textbf{Gains from escalation.}
\label{sec:pays}\label{sec:select}
With the monitor fixed across habits, we compare Economy and
Persistent with habit alone on matched episodes
(\cref{tab:escalation}, Holm-adjusted $p<0.05$ across 18 tests).
Neither policy significantly improves success on held-out
LIBERO or LIBERO-Plus. On CF-Goals, Persistent with our monitor raises
E1's success from 29.3\% to 39.0\% ($+9.7$ points,
95\% CI $[4.0,15.5]$) while using 26\% fewer
reasoning tokens than D0.
Under the same escalation schedule, random
triggering and a fixed timeout yield smaller,
and insignificant gains over E1
of 4.2 and 3.2 percentage points, respectively.
Among episodes without intervention, E1 achieves
97.4\% success with our monitor, compared with
47.4\% under random triggering, suggesting that
our monitor effectively identifies episodes
that habitual execution can handle independently.
This benefit extends to stronger habits, with
the same frozen monitor improving OPD-R-avg
from 33.5\% to 42.5\% under Persistent.
\begin{table*}[t]
\centering
\caption{Success and reasoning cost of escalation. Highlighted signed values show significant changes over habit alone (Holm $p<0.05$). Bold: best; underline: second per benchmark.}
\label{tab:escalation}
\footnotesize
\setlength{\tabcolsep}{5.5pt}
\snTablePad{9}
\renewcommand{\arraystretch}{0.98}
\definecolor{snDecline}{HTML}{FBE8E5}
\definecolor{snDeclineInk}{HTML}{8C3A32}
\begin{tabular}{llccccccc}
\toprule
& & \multicolumn{4}{c}{Success (\%) $\uparrow$}
  & \multicolumn{3}{c}{Reasoning tokens / ep (k) $\downarrow$} \\
\cmidrule(lr){3-6}\cmidrule(lr){7-9}
Benchmark & Model & Habit & Economy & Persistent & D0 & Economy & Persistent & D0 \\
\midrule
Held-out LIBERO (600) & E1
& 78.3 & \underline{78.8} & 78.5 & \textbf{83.7} & \textbf{7.0} & \underline{14.3} & 27.1 \\
\addlinespace[2.5pt]
\multirow{2}{*}{LIBERO-Plus (280)} & E1
& 57.6 & 60.0 & 57.5 & \multirow{2}{*}{65.7}
& \underline{13.5} & 24.4 & \multirow{2}{*}{41.8} \\
& OPD-R-avg & 65.7 & \textbf{68.9} & \underline{66.8} & & \textbf{10.2} & 22.3 & \\
\addlinespace[2.5pt]
\multirow{2}{*}{LIBERO-Pro (300)} & E1
& 41.8 & 45.0 & 44.3 & \multirow{2}{*}{\textbf{62.7}}
& \underline{16.5} & 40.2 & \multirow{2}{*}{50.3} \\
& OPD-F & 48.9 & 48.0 & \underline{52.3} & & \textbf{13.9} & 33.6 & \\
\addlinespace[2.5pt]
\multirow{2}{*}{CF-Goals (200)} & E1
& 29.3 & 28.5
& \cellcolor{snFocus}\textcolor{snInk}{39.0 {\scriptsize\textbf{($+$9.7)}}}
& \multirow{2}{*}{\textbf{48.0}}
& \underline{30.1} & 60.6 & \multirow{2}{*}{81.4} \\
& OPD-R-avg & 33.5 & 36.5
& \cellcolor{snFocus}\textcolor{snInk}{\underline{42.5} {\scriptsize\textbf{($+$9.0)}}}
& & \textbf{26.9} & 71.3 & \\
\addlinespace[2.5pt]
\multirow{2}{*}{LIBERO-Long (100)} & E1
& 3.3 & 10.0
& \cellcolor{snFocus}\textcolor{snInk}{19.0 {\scriptsize\textbf{($+$15.7)}}}
& \multirow{2}{*}{\textbf{51.0}}
& \underline{27.6} & 95.8 & \multirow{2}{*}{96.5} \\
& E1+Long & \underline{43.7} & 35.0
& \cellcolor{snDecline}\textcolor{snDeclineInk}{29.0 {\scriptsize\textbf{($-$14.7)}}}
& & \textbf{23.7} & 85.3 & \\
\bottomrule
\end{tabular}
\end{table*}

\begin{figure}[t]
  \centering
  \includegraphics[width=0.92\linewidth]{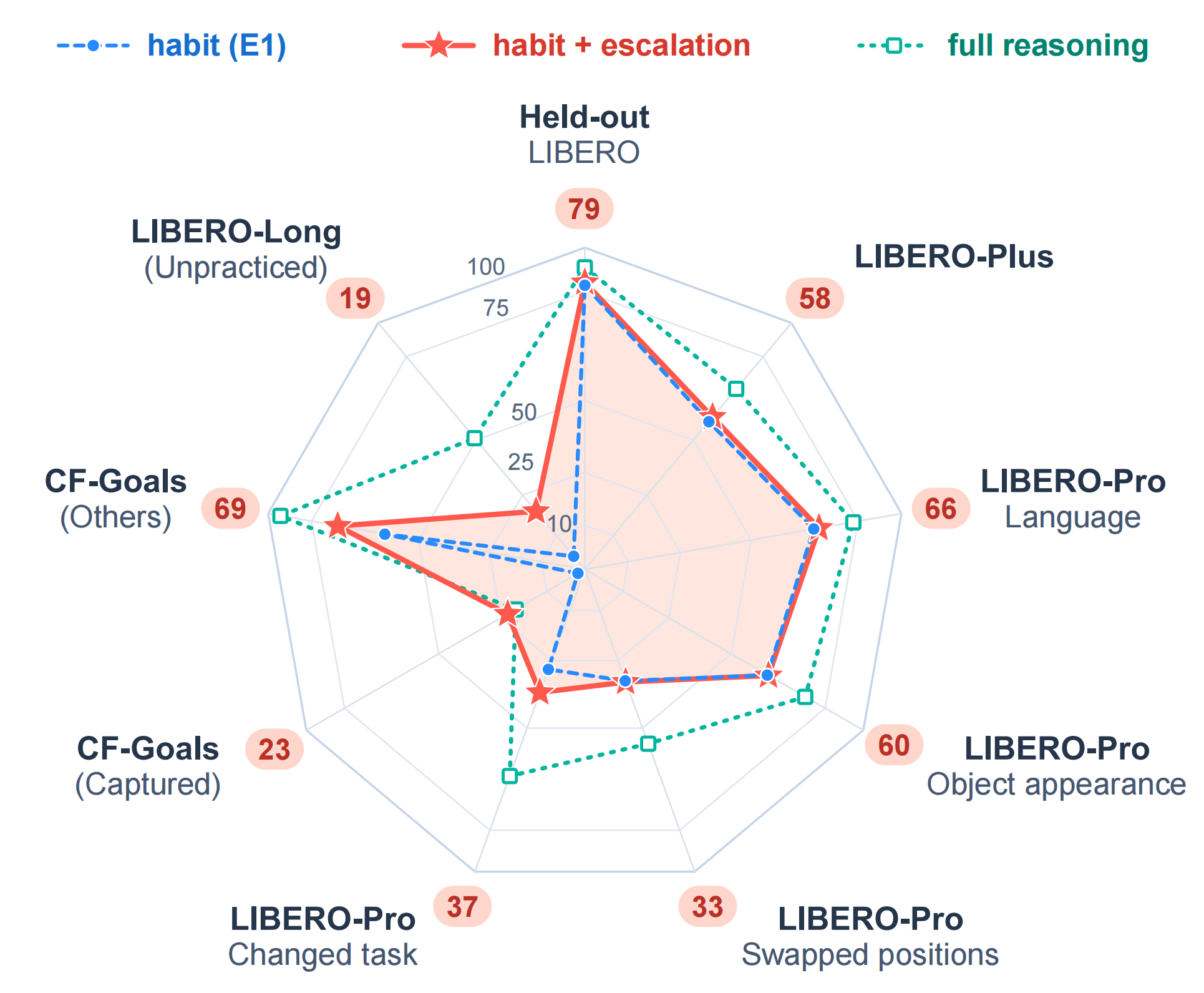}
\caption{Success rates (\%) across task groups.
Boxed values indicate E1 with Persistent.}
  \label{fig:pays}
\end{figure}

\textbf{Limits of recovery.}
\label{sec:first}
Across 21 subsets, Persistent tends to help more where D0
has a larger advantage over the habit (\cref{fig:pays,app:protocol}).
The time left at intervention can limit this gain (\cref{eq:gain}).
On LIBERO-Pro, Persistent recovers only 2.5 of the 20.9
points separating E1 from D0. In 56--65\% of flagged episodes
that D0 solves from the outset, fewer turns remain at the
trigger than D0 uses to solve the full task.
On LIBERO-Long, the benefits of escalation
depend strongly on prior practice.
Before practice, Persistent improves success
by 15.7 percentage points but remains far below
D0 (19.0\% vs.\ 51.0\%) at comparable reasoning
costs. Even adding an initial deliberate turn
raises success to only 30.0\% ($p=0.001$ vs.\ D0).
After practice (\cref{sec:practice}), Persistent
instead reduces success by 14.7 percentage points.
The monitor triggers in every episode,
flagging gripper reopening even when it marks
successful subtask completion.
As practice strengthens the habit, the criteria
for returning to deliberation may also need
to evolve.

\subsection{Learning from Practice and Deployment}
\label{sec:practice}

While escalation enables the agent to overcome
the limitations of its current habits, practice
can expand what the agent performs habitually.
We investigate how habits evolve with increasing
practice, extend to new tasks and embodiments,
and improve through successful deployment
experiences.

\begin{figure}[t]
  \centering
  \includegraphics[width=0.95\columnwidth]{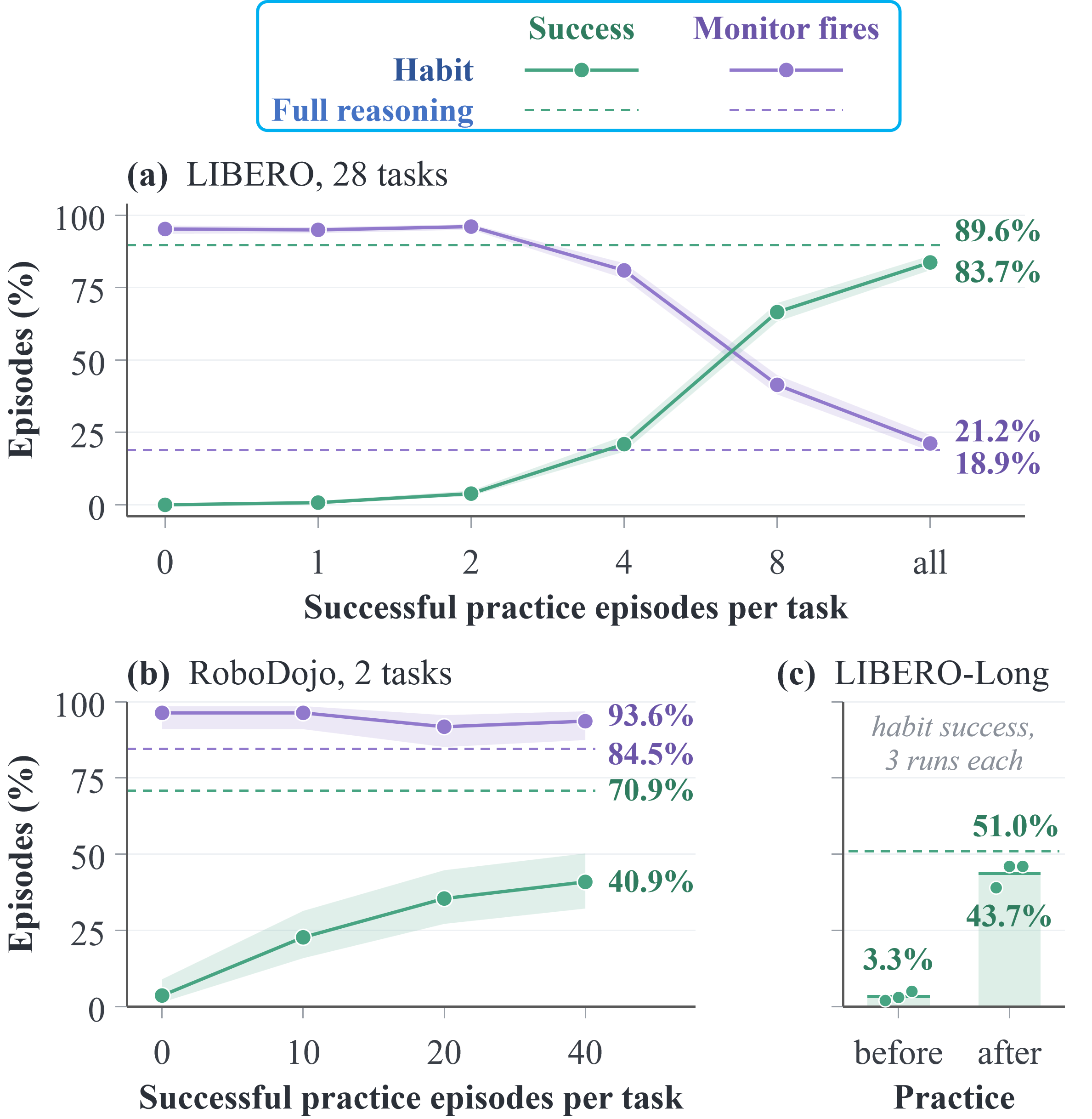}
  \caption{Effect of practice on habitual success
  and monitor trigger rates across (a) LIBERO,
  (b) RoboDojo, and (c) LIBERO-Long.
  Dashed lines indicate full deliberation.}
  \label{fig:practice}
\end{figure}

\textbf{Scaling with practice.}
We vary the number of successful trajectories
consolidated per task using the Stage~1 objective,
keeping the behavioral monitor fixed.
Across 28 familiar tasks with successful practice
data, we consolidate 1, 2, 4, 8, or all available
trajectories per task.
On 280 held-out episodes, habitual success
increases from 0.0\% to 0.8\%,
3.9\%, 21.0\%, 66.5\%, and 83.7\%, respectively
(\cref{fig:practice}(a)).
Meanwhile, the monitor's trigger rate decreases
from 95.2\% to 21.2\%, approaching that of D0 (18.9\%).
These results demonstrate that repeated practice
progressively strengthens habitual execution
and reduces the need for deliberation.

\textbf{Generalization across tasks and embodiments.}
On long-horizon LIBERO-Long, consolidating D0's 94 successful
trajectories from 200 practice episodes alongside
E1's original data raises habitual success from
3.3\% to 43.7\%, approaching D0's 51.0\%
(\cref{fig:practice}(c)).
The resulting habit (E1+Long) also retains
performance on familiar tasks (80.1\% vs.\
78.3\% for E1).
We further evaluate consolidation on a simulated
dual-arm robot in RoboDojo~\cite{robodojo},
covering general pick-up and block alignment.
With 10, 20, and 40 successful trajectories
per task, habitual success on 110 held-out
layouts increases from 3.6\% without practice
to 22.7\%, 35.5\%, and 40.9\%, respectively
(\cref{fig:practice}(b)).
This closes 55\% of the performance gap to D0
(95\% CI $[42,70]$), demonstrating that the
benefits of consolidation extend across tasks and robot embodiments.

\textbf{Learning from deployment.}
To test whether rescued deployments yield lasting habits, we run E1 with Persistent on 300 CF-Goals episodes and consolidate all turns from successful episodes alongside E1's data.
On the 200 evaluation episodes, habitual success rises from 29.3\% to 38.5\% ($+9.2$ points, 95\% CI $[5.5,12.8]$)---matching E1 with Persistent (39.0\%) at zero reasoning tokens---and pairing the updated habit with Persistent matches OPD-R-avg with Persistent (42.5\%) using 19\% fewer
reasoning tokens ($p=0.01$).
Consolidating only post-intervention turns yields a similar habit (39.0\%), but with Persistent reaches 45.5\% (vs.\ 48.0\% for D0) using 48\% fewer reasoning tokens.

\subsection{Real-World Experiments}
\label{sec:real}

\begin{figure}[t]
  \centering
  \includegraphics[width=0.9\linewidth]{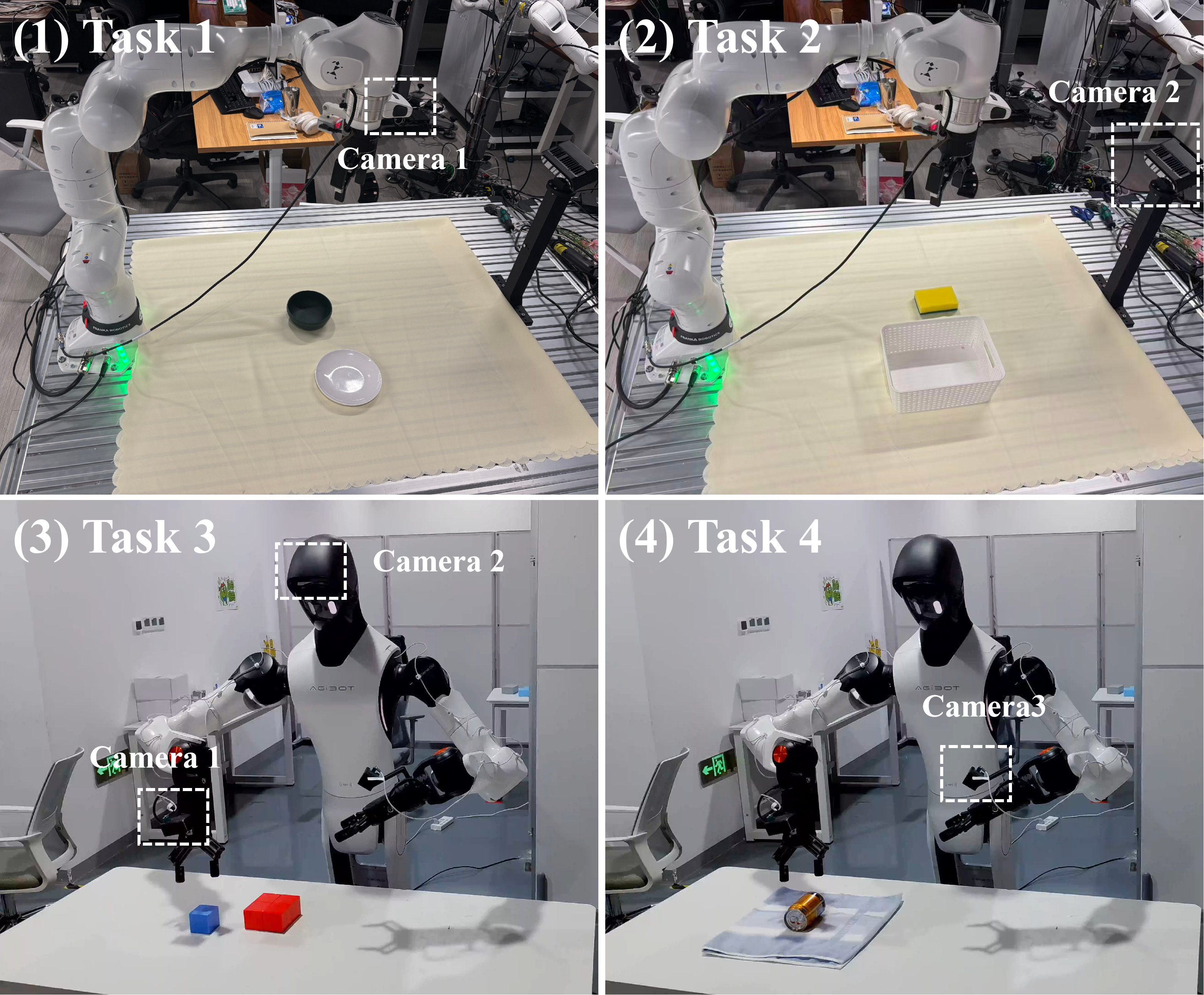}
\caption{Overview of the four real-world manipulation tasks and camera setups: (1)~Bowl, (2)~Sponge (Franka); (3)~Block, (4)~Soda Can (AgiBot G2).}
  \label{fig:real-world}
\end{figure}

We evaluate on a Franka arm and an AgiBot G2 across four manipulation tasks (20 trials each): placing a bowl on a plate, putting a sponge into a basket, stacking a block, and standing a soda can upright (\cref{fig:real-world}, Tasks 1--4; \cref{tab:real}). Consistent with simulation, disabling reasoning (H0) fails completely (0\% on all tasks).
Consolidating the agent's own real-world practice into E1 recovers strong zero-reasoning execution: on AgiBot G2 it matches or exceeds D0 on both tasks (90\% vs.\ 75\% and 55\% vs.\ 50\%) and outperforms $\pi_{0.5}$-SFT by 25 points, while on Franka it matches or exceeds $\pi_{0.5}$-SFT
(30\%/45\% vs.\ 30\%/40\%) though trailing D0 (55\%/65\%).
E1 reduces median inference time from 20.9\,s to 2.9\,s (7.2$\times$ faster) and total per-turn latency from 25.1\,s to 5.3\,s (4.8$\times$), cutting generated tokens from 1{,}427 to 114.

\begin{table}[t]
\centering
\caption{Real-robot results: success (\%) and per-turn medians for model, execution, and total time (s), plus generated tokens. Bold: best; underline: second.}
\label{tab:real}
\footnotesize
\setlength{\tabcolsep}{2.0pt}
\snTablePad{9}
\begin{tabular}{lcccccccc}
\toprule
 & \multicolumn{2}{c}{Franka $\uparrow$} & \multicolumn{2}{c}{AgiBot G2 $\uparrow$} & \multicolumn{3}{c}{Time (s) $\downarrow$} & \\
\cmidrule(lr){2-3}\cmidrule(lr){4-5}\cmidrule(lr){6-8}
Policy & Bowl & Sponge & Block & Can & Mod. & Exec & Tot. & Tok.\,$\downarrow$ \\
\midrule
D0 & \textbf{55} & \textbf{65} & \underline{75} & \underline{50} & 20.9 & 3.7 & 25.1 & 1{,}427 \\
H0 & 0 & 0 & 0 & 0 & \underline{2.1} & 3.3 & 5.4 & \textbf{108} \\
$\pi_{0.5}$-SFT & \underline{30} & 40 & 65 & 30 & \textbf{0.7} & \underline{2.6} & \textbf{3.4} & -- \\
\rowcolor{snFocus}
\textcolor{snInk}{\textbf{E1 (ours)}} & \textcolor{snInk}{\underline{30}} & \textcolor{snInk}{\underline{45}} & \textcolor{snInk}{\textbf{90}} & \textcolor{snInk}{\textbf{55}} & \textcolor{snInk}{2.9} & \textcolor{snInk}{\textbf{2.4}} & \textcolor{snInk}{\underline{5.3}} &
\textcolor{snInk}{\underline{114}} \\
\bottomrule
\end{tabular}
\end{table}

\subsection{Capture Errors and Goal Generalization}
\label{sec:capture}

A \emph{capture error} occurs when a familiar
habit overrides the current goal~\cite{norman1981slips}.
On two CF-Goals tasks, we count placing a bowl
or cream cheese \emph{on} the stove instead of
\emph{in front of} it as capture, even if later
corrected (\cref{tab:capture}).

\textbf{Habit strength and goal generalization.}
Despite its superior performance on familiar
tasks, OPD-R-avg exhibits a substantially higher
capture rate than E1 (83.3\% vs.\ 40.8--47.5\%).
It reproduces the practiced bowl placement in
all 60 episodes and places the cream cheese
on the stove in 40 of 60 episodes, despite
never practicing this object--destination pair.
This suggests that habitual preferences for
familiar destinations can generalize across objects.

Capture errors also occur across different
policy architectures.
The capture rate reaches 90.0\% for
$\pi_{0.5}$-SFT and 45.0\% and 60.0\% for
SPAR's non-thinking and short-reasoning modes,
respectively~\cite{spar}.
In comparison, full deliberation (D0) reduces
the capture rate to 7.5\%, suggesting that
explicit reasoning can help override familiar
routines when goals change (\cref{app:pro}).

\textbf{Limitations of behavioral monitoring.}
Capture errors pose a challenge
for our monitor because an agent
can execute an incorrect goal fluently.
In 86\% of captured episodes, our monitor
triggers only after the object reaches the stove.
Even initiating the episode with a deliberate
action before switching to E1 increases the
capture rate to 82.5\% ($p<0.001$).
These findings underscore the importance of
sustained reasoning for generalization under
goal shifts.
Effective monitoring may likewise require
reasoning and grounding capabilities to
anticipate deviations from the intended goal.

\textbf{Learning to recover from capture errors.}
We further examine how learning from deployment
affects capture errors on the two capture-prone
tasks in CF-Goals.
Consolidating all turns of successful deployment
trajectories increases habitual success from
1.7\% to 15.8\%, while simultaneously increasing
the capture rate from 40.8\% to 64.2\%.
Restricting supervision to post-intervention
turns further raises success to 20.0\%, yet
capture reaches 75.8\% (\cref{tab:recon}).
Since the monitor typically triggers after
capture, post-intervention supervision primarily
teaches recovery from incorrect placements,
leaving initial actions largely influenced by
the replayed E1 trajectories.
These findings reveal a distinction between
learning to recover from errors and learning
to prevent them.
An agent becomes more proficient at correcting
its mistakes while becoming more likely to
repeat them.

\section{Discussion and Limitations}
\label{sec:discussion}
\textbf{Takeaways.}
Consolidating a robot-use agent's own practice amortizes the \emph{outcomes} of practiced reasoning into a fast habit, not the reasoning itself.
Habits therefore match full deliberation on familiar tasks and perceptual shifts, yet remain vulnerable to structural changes and capture errors---a failure mode avoided only by
open-ended, goal-checking reasoning.
Second Nature balances this trade-off through division of labor: act by habit when practiced, escalate to reasoning when its lead is large, and consolidate new successes so deliberation
gradually becomes habit.

\textbf{Limitations and future work.}
Our proprioceptive monitor, calibrated on short tasks, over-triggers on multi-step tasks and detects capture only after the wrong placement, pointing toward goal- and phase-aware
monitoring.
In addition, reverse-KL distillation retains a stall attractor, and reconsolidating recoveries teaches correction rather than prevention; closed-loop distillation is a natural next step.

\section*{Impact Statement}
This paper presents work whose goal is to advance machine learning for robot control. Agents that act on physical robots can cause harm when they fail. Our method keeps the agent's original reasoning available as a fallback, and most of our evaluation runs in simulation. All
real-robot trials are conducted on tabletop tasks with lightweight objects under continuous human supervision, with workspace bounds, conservative velocity limits, and an accessible emergency stop. We see no further societal consequences that must be highlighted here.

\section*{AI Use Statement}
The authors used generative AI tools (including large language models and AI coding assistants) to assist with writing and debugging experimental and analysis code, scripting and scheduling simulation experiment runs, and polishing the grammar, clarity, and presentation of the manuscript. These tools were not used to generate core research ideas, scientific claims, experimental results, or citations. All AI-assisted code, experiment configurations, and text edits were independently reviewed, tested, and verified by the authors, who take full responsibility for the correctness of the implementation, reported results, and final content of the paper.

\bibliography{references}
\bibliographystyle{icml2027}

\newpage
\appendix
\onecolumn
\section{Training Details}
\label{app:training}
\subsection{Stage 1: Sources of Action Supervision}
\label{app:stage1}

State SFT, Hybrid SFT, and E1 each train a fresh adapter on the same
frozen base model using hard action labels (\cref{eq:sft,tab:stage1}).
They differ in how they obtain these labels. We retain the system prompt,
instruction, observations, and executed actions, remove all reasoning
traces, and supervise only the current action tokens. We evaluate the
final checkpoint of each method.

\textbf{E1.}
For each task in LIBERO-Spatial, LIBERO-Object, and LIBERO-Goal,
we reserve trials 0--19 for practice, 20--24 for development, and
25--34 for evaluation. We use seeds 42 and 100 for development and
evaluation. For E1, we collect all 383 successful D0 trajectories
from practice trials 0--15 and use the executed actions at all
3{,}772 turns as targets. We apply a rank-64 adapter with $\alpha=32$
to all linear layers, including the MLP. E1 trains for 748 steps
(3.2 epochs) with batch size 16, a learning rate of $10^{-4}$,
10 warm-up steps, and cosine decay.

\textbf{State SFT.}
We run H0 for 240 episodes on practice trials 0--7. At each visited
state, D0 generates one action label conditioned on the executed
action history and its own previous reasoning (temperature 1.0,
top-$p$ 0.95). Discarding invalid or truncated labels leaves
3{,}674 examples. We create 580 additional stalled states by appending
one to three all-zero actions to sampled histories and label them
in the same way. We resample the resulting 4{,}254 examples with
replacement to obtain 5{,}184 training examples and use E1's
748-step training schedule.

\textbf{Hybrid SFT.}
We combine the same 4{,}254 state-level examples with all 930 turns
from 97 successful D0 trajectories on practice trials 9--12.
We shuffle the 5{,}184 examples and weight each equally. After
648 steps (two epochs), we train for another 100 steps on the
same data at a learning rate of $10^{-5}$.

\begin{table}[htbp]
\centering
\caption{Stage~1 supervision on held-out LIBERO. Directional agreement
and task success are percentages averaged over three runs.
$\Delta$D0 is the paired success difference from D0 (83.7\%, one run)
in percentage points with a 95\% confidence interval.}
\label{tab:stage1}
\small
\setlength{\tabcolsep}{9pt}
\renewcommand{\arraystretch}{1.12}
\snTablePad{6}
\begin{tabular}{lccccc}
\toprule
 & \multicolumn{2}{c}{Training examples} &
 \multicolumn{3}{c}{Held-out LIBERO} \\
\cmidrule(lr){2-3}\cmidrule(lr){4-6}
\rowcolor{snHeader}
Model & Per-state labels & Trajectory turns & Agreement & Success & $\Delta$D0 [95\% CI] \\
\midrule
State SFT  & 5{,}184 & 0        & 95.6 & 21.4 & $-62.2\;[-66.3,-58.2]$ \\
Hybrid SFT & 4{,}254 & 930      & 94.4 & 57.2 & $-26.4\;[-29.7,-23.1]$ \\
\rowcolor{snFocus}
E1         & 0       & 3{,}772 & 92.6 & \textbf{78.3} & $-5.3\;[-7.4,-3.3]$ \\
\bottomrule
\end{tabular}
\end{table}

\textbf{First-move agreement and task success.}
We measure success on all 600 held-out episodes. For directional
agreement, we compare the sign of the first lateral movement with
D0's on the same initial state. We restrict this comparison to the
566 episodes (283 states, two seeds) in which D0 moves at least
1\,cm laterally. State SFT agrees with D0 most often (95.6\%) but
solves the fewest episodes (21.4\%). Hybrid SFT raises success to
57.2\%, still 21.1 percentage points below E1. The ranking by first-move
agreement thus reverses the ranking by task success. The methods also
differ in state coverage and the number of successful trajectories,
so the comparison cannot isolate the effect of temporal coherence.

\textbf{Variability across teacher samples.}
We separately sample eight D0 actions at each of 50 stalled states
visited by early distilled policies. Along the axis of motion, the
eight samples yield an average of 3.6 distinct displacements per
state after rounding to 0.01. At 14 of the 50 states (28\%), D0
proposes moves in both directions. Independently sampled corrections
can therefore conflict across turns.

\textbf{Overfitting check.}
On 150 episodes from the training trials, E1 succeeds in 79.3\%
of episodes across three runs, compared with 79.8\% for D0 on the
same trials. E1 succeeds in 78.7\% of 300 development episodes and
78.3\% of 600 held-out episodes.

\subsection{Stage 2: On-Policy Distillation}
\label{app:stage2training}

\textbf{Training data and objectives.} States come from E1's closed-loop rollouts on practice trials 12--19
(2{,}784 states). At each state the teacher is the deliberate mode on the base weights with its own reasoning
history, sampled once (OPD-R, OPD-F) or four times and averaged in probability space (OPD-R-avg). Unless noted
otherwise, the loss weights the on-policy objective and the replay of stage-1 data equally. OPD-R ($K{=}1$) and
the calibration ablation of OPD-R-avg (OPD-R-avg$^*$) add the no-op penalty
$\max\big(0,\log\pi_\phi(\text{no-op})-\log\bar p_T(\text{no-op})\big)$ with weight 1; OPD-R-avg itself and
OPD-F, which uses forward KL on the teacher's samples, do not. We also evaluate three ablations of the joint
objective: SFT+ uses stage-1 replay alone; On-policy SFT replaces distillation with hard-label cross-entropy
averaged across the four teacher-sampled actions per on-policy state plus equal-weight stage-1 replay; and
OPD-R-avg (no replay) uses the same $K{=}4$ reverse-KL objective with replay weight set to 0. All seven models
start from E1 and train for 300 steps (1.7 epochs) at learning rate $10^{-4}$ with cosine decay and 4 warm-up
steps, saving a checkpoint every 50 steps.

\textbf{Checkpoint selection.} Before looking at any development result, we fixed the rule: for each model, run
every checkpoint twice on 150 development episodes and take the one with the highest mean success, preferring the
earlier step when two are within one point. \Cref{tab:devcurves} lists all checkpoints. KL to the teacher on 500
unseen states was recorded for the original five-model sweep but not used for selection.

\begin{table}[h]
\centering
\caption{Development success (\%, two runs of 150 episodes) by stage-2 step; selected checkpoints in bold.}
\label{tab:devcurves}
\footnotesize
\snTablePad{7}
\begin{tabular}{lcccccc}
\toprule
\rowcolor{snHeader}
Model & 50 & 100 & 150 & 200 & 250 & 300 \\
\midrule
SFT+ & 68.7 & 70.7 & 75.0 & 71.7 & \textbf{79.0} & 80.0 \\
On-policy SFT & 74.7 & 76.7 & 77.0 & 78.3 & \textbf{83.0} & 82.7 \\
OPD-F & 70.3 & 71.0 & 68.7 & 81.3 & 79.3 & \textbf{83.3} \\
OPD-R ($K{=}1$) & 71.3 & 77.0 & 75.7 & 80.3 & \textbf{83.3} & 81.3 \\
\rowcolor{snFocus}
OPD-R-avg ($K{=}4$) & 66.7 & 79.7 & 80.0 & 83.7 & 84.0 & \textbf{85.3} \\
OPD-R-avg (no replay) & 66.3 & 71.0 & 76.7 & 82.3 & \textbf{85.7} & 84.3 \\
OPD-R-avg$^*$ (+ no-op penalty) & 72.0 & 82.7 & 76.3 & \textbf{84.3} & 83.7 & 82.7 \\
\bottomrule
\end{tabular}
\end{table}

\subsection{VLA Baseline and Additional Practice}

\textbf{$\pi_{0.5}$-SFT.} We fine-tune the public $\pi_{0.5}$ base checkpoint~\cite{pi05}, pre-trained on over 10k hours of robot data, on E1's 383 successful episodes, replayed exactly in the simulator to recover the actions at the controller's frequency. Its training loop takes 41 H200 GPU-hours for 10{,}000 steps, against 12 for E1's three epochs, and checkpoint selection takes 12 more; E1 uses no selection. The checkpoint is chosen as for our habits, by mean success over two runs of 150 development episodes, evaluated every 2{,}500 steps (64.0, 70.3, 67.7, and 65.0\% at steps 2{,}500 to 10{,}000); we retrain to the best step and save it (68.7\% at step 5{,}000). It receives the same instructions and initial states as our agent and is evaluated three times on every benchmark.

\textbf{Practice on LIBERO-Long.} The deliberate mode runs 200 episodes on trials 10--29 of the ten LIBERO-Long tasks and succeeds in 94. Their 2{,}088 turns are mixed with E1's 3{,}772 and trained with the stage-1 recipe for 1{,}162 steps. Evaluation uses trials 0--9, which do not overlap with practice.

 \textbf{Practice consolidation.} Every simulated practiced habit (LIBERO-Long, RoboDojo, reconsolidation) is a new adapter trained from the base weights, not from E1's adapter, with E1's recipe and $\mathrm{round}(748\,n/3{,}772)$ steps for $n$ turns, which keeps E1's 3.2 epochs, and without checkpoint selection. LIBERO-Long and reconsolidation add E1's 3{,}772 turns to the new successes; RoboDojo, on another robot and simulator, uses its own successes alone (55, 105, and 214 steps, with 5 warm-up steps), so its curve starts from H0, as does the LIBERO curve of \cref{fig:practice}a; on LIBERO-Long, whose new habit includes E1's data, the habit before practice is E1. Real-robot per-task consolidation schedules are detailed in \cref{app:real}.

\section{Evaluation Protocol}
\label{app:protocol}
\textbf{Sampling and noise.} Following PEAR, every policy samples at temperature 1.0 and top-p 0.95 without a fixed per-request seed, so repeated runs differ: three runs of E1 on the 600 held-out episodes succeed in 77.8, 78.7, and 78.5\%. Every habit is evaluated three times (the earliest three runs where more exist), the deliberate mode and each escalation policy once, all with the same prompt and on the same initial states. When both sides have three runs, we use an exact sign test on per-state mean success (and additionally report within-state permutation $p$-values where noted). When one side has a single run, a sign test on per-state means is biased (its type-I error was 3.5--24.4\% in null simulations), so we permute run labels within each initial state (10{,}000 permutations; 3.0--4.6\%). Two single runs are compared with an exact McNemar test. Confidence intervals come from 10{,}000 bootstrap resamples of initial states. The 60 comparisons among consolidation methods (five models against E1, SFT+, and D0 on five benchmarks) are corrected with Holm's method; 34 are significant. Adding $\pi_{0.5}$-SFT against E1, SFT+, and D0 (75 comparisons) or also against OPD-R-avg (80) changes none of these decisions. The two additional stage-2 ablations (On-policy SFT and OPD-R-avg without replay) are compared against OPD-R-avg across all five benchmarks as a separate family of 10 comparisons (Holm-corrected; On-policy SFT is significantly below OPD-R-avg on LIBERO-Plus, $p=0.002$). The 18 comparisons of escalation with the habit in \cref{tab:escalation} form a second family (4 significant), and OPD-R-avg against its calibration ablation a third, of five.

\textbf{Gain against lead.} \Cref{fig:pays} relates, over 21 slices of the benchmarks by perturbation type, goal group, and habit, the deliberate mode's lead over the habit to the gain of persistent escalation. The two are measured against different habit runs, so that the noise of one run does not enter both. We fixed one pairing in advance (lead from the first run, gain against the second): it gives $r=0.42$ (95\% CI $[-0.001, 0.74]$, $p=0.064$). Single pairings range from 0.31 to 0.63; averaged over all six ordered pairings of the three runs, $r=0.52$ ($[0.21, 0.74]$, $p=0.009$), the value in \cref{sec:pays}.

\textbf{Benchmarks.} \Cref{tab:tiers} groups the benchmarks by what each mode has seen. LIBERO-Long has 100 evaluation episodes, LIBERO-Plus 560 (spatial and goal suites), and LIBERO-Pro 300. CF-Goals comprises 200 episodes across ten counterfactual goals (20 per goal).

\begin{table}[h]
\centering
\caption{Benchmarks grouped by what each mode has seen.}
\label{tab:tiers}
\footnotesize
\setlength{\tabcolsep}{3pt}
\snTablePad{3}
\begin{tabular}{lll}
\toprule
\rowcolor{snHeader}
Tier & Benchmarks & Deliberate / habit \\
\midrule
Familiar & LIBERO spatial, object, goal (held-out states) & practiced / consolidated \\
\rowcolor{snBand}
Practiced, not consolidated & LIBERO-Long; RoboDojo general pick-up and align blocks & practiced / not consolidated \\
New to both & LIBERO-Plus, LIBERO-Pro, CF-Goals & new / new \\
\bottomrule
\end{tabular}
\end{table}

\textbf{Prompts.} Both modes use the system prompt with the effort instruction. Running the habit with or without the instruction changes its success by at most 6.0 points on any of eight benchmarks, never significantly ($p\geq0.21$).

\textbf{Token counts.} Reasoning tokens are counted with the model's tokenizer from the raw outputs, including the first turn, whose opening tag is part of the prompt, and turns cut off before the reasoning closed. Action tokens are not counted as reasoning.

\textbf{Time.} Each mode runs on its own H200 GPU in a single session; escalation uses both. On 30 held-out episodes per mode, the habit takes 10.8\,s per episode and 1.1\,s per turn at the median, against 162.9\,s and 13.6\,s for the deliberate mode; in means the habit is about 37 times faster per episode.

\section{Prompt Format and Weights of the Deliberate Mode}
\label{app:format}
The base agent receives its reasoning effort as a sentence at the start of the system prompt. Where this sentence appears controls how long the agent reasons (\cref{tab:format}). Without it, the deliberate mode reasons about a third as long on its first turn and succeeds in 21.3\% instead of 84.0\%. Appended to the current user turn, it restores success but doubles the median reasoning per turn, and some turns run past 100k tokens. We therefore keep the sentence in the system prompt of both modes, with the habit's reasoning block left empty. The history then has the same prefix in both modes.

\begin{table}[h]
\centering
\caption{Effort instruction and weights of the deliberate mode (150 held-out episodes; deliberate-mode results only). Tokens: median per turn.}
\label{tab:format}
\footnotesize
\snTablePad{5}
\begin{tabular}{llccc}
\toprule
\rowcolor{snHeader}
Mode & Configuration & Success (\%) & Tokens/turn & First-turn chars \\
\midrule
Deliberate & original (instruction in system prompt) & 84.0 & 713 & 10.4k \\
\rowcolor{snBand}
Deliberate & no effort instruction & 21.3 & 511 & 3.8k \\
Deliberate & instruction appended to the user turn$^\dagger$ & 84.1 (87.7) & 1{,}171 (580) & 12.7k (10.0k) \\
\rowcolor{snBand}
Deliberate & original, with E1's adapter on & 85.3 & 241 & 3.3k \\
Habit & E1, original habit prompt & 73.3 & -- & -- \\
\rowcolor{snBand}
Habit & E1, instruction in system prompt, empty reasoning & 76.7 & -- & -- \\
\bottomrule
\multicolumn{5}{@{}l}{\scriptsize $^\dagger$On the 138 of 150 episodes that finished, with the original format on the same episodes in parentheses; the rest were stopped after single turns exceeded 50 minutes.}
\end{tabular}
\end{table}

\begin{table}[h]
\centering
\caption{Time to the first token of the deliberate mode after a switch (one H200, median of 5).}
\label{tab:switch}
\footnotesize
\snTablePad{5}
\begin{tabular}{lcccc}
\toprule
\rowcolor{snHeader}
Switch at & Prompt tokens & Same weights, cache hit & Adapter off, first turn & Adapter off, later turns \\
\midrule
Turn 5 & 5.0k--5.8k & 47 ms & 490 ms & 137 ms \\
\rowcolor{snBand}
Turn 10 & 9.8k--10.6k & 53 ms & 918 ms & 158 ms \\
Turn 20 & 19.3k--20.1k & 75 ms & 1{,}775 ms & 181 ms \\
\bottomrule
\end{tabular}
\end{table}

\section{Detecting Failing Habits}
\label{app:triggers}
\textbf{Monitor.} From the executed end-effector positions and gripper widths, the monitor counts backtracks (a return to within 5\,cm of a position visited earlier), oscillations (sign flips of the motion along one axis by at least 2\,cm), and re-openings of the gripper after a grasp. We searched thresholds on 240 practice episodes of E1 (191 successes, 49 failures) and picked the combination with the largest Youden index among those that fire on at most 10\% of successes: backtracks $\geq 3$, oscillations $\geq 4$, or any re-opening. On held-out episodes it fires on 7.6\% of successes (three runs of E1), as on the practice episodes (7.9\%). The timeout of \cref{tab:triggers} fires at turn 11, as in the online control of \cref{sec:select}; the turn that the same selection rule picks on 300 development episodes, 12, matches the monitor's recall (92.7\%) with fewer false alarms (6.0\%), but 8 turns after the first sign at the median, against 3.

\textbf{Learned triggers.} The learned classifier of \cref{tab:triggers} is an L2-regularized logistic regression on the habit's own features at each turn (mean and minimum log-probability of the action digits, the entropy of the first digit, the probability of a zero first digit on each axis, whether the last action was all zero and how many all-zero actions precede it, the turn index, and the task phase), trained on 583 practice states to predict whether the deliberate mode would act differently.

\textbf{Transfer to other habits.} \Cref{tab:t3transfer} replays the frozen monitor on the evaluation runs of the stage-2 habits. It fires less often on both OPD-R-avg habits than on E1 and flags fewer of their successes on three of four benchmarks, while catching as many of their failures; on OPD-R-avg it flags every episode that ends in a stall before the stall begins. With a single teacher trace (OPD-R), recall falls to 66--92\% because many failures end with an invalid action before the monitor can fire (\cref{app:opd}); treating an invalid action as a trigger restores recall to 94--100\%.

\begin{table}[h]
\centering
\caption{The frozen monitor on four habits (\%, three runs each; OPD-R-avg$^*$ denotes OPD-R-avg with the no-op calibration penalty). Fired: of episodes; flagged: of successes; recall: of failures; unflagged: success when it never fires.}
\label{tab:t3transfer}
\footnotesize
\snTablePad{6}
\begin{tabular}{llcccc}
\toprule
\rowcolor{snHeader}
Benchmark & Habit & Fired & Flagged & Recall & Unflagged \\
\midrule
Held-out LIBERO (600) & E1 & 26.0 & 7.6 & 92.6 & 97.8 \\
 & OPD-R-avg & 19.0 & 5.2 & 95.3 & 99.1 \\
 & OPD-R-avg$^*$ (+ calibration) & 21.2 & 6.6 & 93.7 & 98.7 \\
 & OPD-F & 26.2 & 10.0 & 95.9 & 99.0 \\
\rowcolor{snBand}
LIBERO-Plus (560) & E1 & 46.9 & 11.3 & 95.5 & 96.4 \\
\rowcolor{snBand}
 & OPD-R-avg & 35.7 & 5.4 & 94.1 & 96.9 \\
\rowcolor{snBand}
 & OPD-R-avg$^*$ (+ calibration) & 39.1 & 6.2 & 95.9 & 97.6 \\
\rowcolor{snBand}
 & OPD-F & 43.5 & 11.4 & 95.6 & 97.1 \\
LIBERO-Pro (300) & E1 & 62.2 & 15.2 & 96.0 & 93.8 \\
 & OPD-R-avg & 55.6 & 16.1 & 96.8 & 96.5 \\
 & OPD-R-avg$^*$ (+ calibration) & 59.9 & 14.6 & 97.0 & 95.8 \\
 & OPD-F & 59.3 & 18.6 & 98.3 & 97.8 \\
\rowcolor{snBand}
CF-Goals (200) & E1 & 80.8 & 35.2 & 99.8 & 99.1 \\
\rowcolor{snBand}
 & OPD-R-avg & 75.3 & 26.4 & 100.0 & 100.0 \\
\rowcolor{snBand}
 & OPD-R-avg$^*$ (+ calibration) & 77.7 & 32.3 & 100.0 & 100.0 \\
\rowcolor{snBand}
 & OPD-F & 84.5 & 50.0 & 100.0 & 100.0 \\
\bottomrule
\end{tabular}
\end{table}

\textbf{Multi-step tasks.} On RoboDojo, aligning blocks re-opens the gripper once per block, so the monitor fires on every episode of the habit at every practice level and on every episode of the deliberate mode; on general pick-up it fires on 87--93\% of habit episodes and 69\% of the deliberate mode's (\cref{tab:robodojo}). After practice on LIBERO-Long, the monitor fires on all 100 evaluation episodes, including all 45 successes. Counting a re-opening only after an empty grasp leaves 44 of 45 successes flagged, because backtracking and oscillation accumulate across the two subtasks. Resetting all counters after each completed placement, decided before looking at LIBERO-Long results, flags 68.4\% of successes on 100 development episodes from trials 30--39, short of the 30\% we required before running it online.

\begin{figure}[t]
\centering
\includegraphics[width=\textwidth]{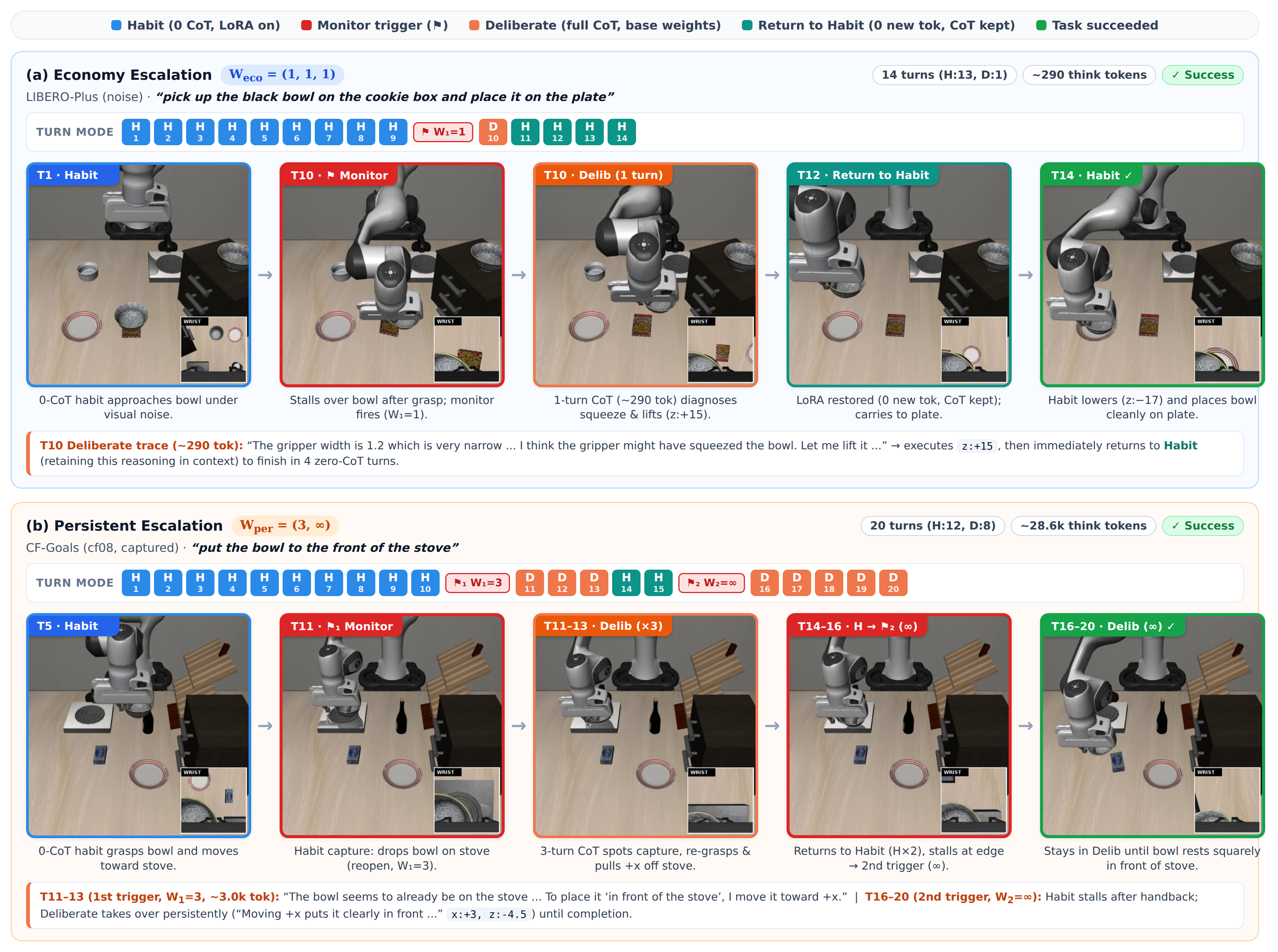}
\caption{\textbf{Qualitative walkthrough of the two behavior-triggered escalation schedules.}
Each panel shows the turn-by-turn mode sequence (\Hmode{}, monitor trigger, \Dmode{}, and return to \Hmode{}
retaining prior reasoning), five synchronized \texttt{agentview}+\texttt{wrist} keyframes, and excerpts from
the actual deliberate reasoning traces.
\textbf{(a)~Economy $\mathbf{W}_{\mathrm{eco}}=(1,1,1)$:} a single ${\sim}290$-token deliberate intervention
resolves a perceptual-noise stall on LIBERO-Plus and immediately hands execution back to zero-CoT \Hmode{}
($14$ turns, $1$ deliberate turn).
\textbf{(b)~Persistent $\mathbf{W}_{\mathrm{per}}=(3,\infty)$:} on a captured counterfactual goal (CF-Goals
\textit{cf08}), a first $3$-turn intervention pulls the bowl off the stove before returning to \Hmode{}; upon a
second stall two turns later, persistent delegation ($W_2=\infty$) completes the novel placement ($20$ turns,
$3+5$ deliberate turns).}
\label{fig:escalation_modes}
\end{figure}

\paragraph{Qualitative examples of the two escalation modes.}
\Cref{fig:escalation_modes} illustrates how the two schedules in \cref{eq:schedule} operate online with the
frozen proprioceptive monitor (\cref{alg:deploy}).
Under the \emph{Economy} schedule $\mathbf{W}_{\mathrm{eco}}=(1,1,1)$ (\cref{fig:escalation_modes}a, LIBERO-Plus
noise), the consolidated \Hmode{} policy executes rapidly for nine zero-CoT turns before stalling above the bowl
after grasping.
The monitor disables the LoRA adapter and allocates a single \Dmode{} turn ($W_1=1$, ${\sim}290$ reasoning
tokens), which diagnoses the narrow gripper state from the wrist view and lifts the bowl clear of the cookie box
(\texttt{z:+15}); control immediately returns to \Hmode{} with the brief reasoning trace retained in context,
completing placement in four zero-CoT turns.
Under the \emph{Persistent} schedule $\mathbf{W}_{\mathrm{per}}=(3,\infty)$ (\cref{fig:escalation_modes}b,
CF-Goals \textit{cf08}), the habit is captured by the practiced stove destination and releases the bowl on the
stove at turn~10.
The resulting gripper re-opening triggers the first intervention ($W_1=3$): three \Dmode{} turns
(${\sim}3.0\mathrm{k}$ tokens) identify the capture error, re-grasp the bowl, and pull it forward toward the
stove's front edge before handing control back to \Hmode{}.
When the habit stalls again near the edge two turns later, the second trigger delegates the remainder of the
episode ($W_2=\infty$) to \Dmode{}, which stays active until the bowl rests cleanly in front of the stove.

\section{On-Policy Distillation}
\label{app:opd}
\textbf{Invalid actions and stalls.} \Cref{tab:noop} counts episodes that end because the habit emits an action the interface rejects, and turns that change nothing: an all-zero arm motion with a gripper command that leaves the gripper as it is, or a rejected action. With one teacher trace, 519 of 1{,}760 OPD-R episodes end with an invalid action, 96.5\% of them at an all-zero arm motion, and 94.8\% with a gripper field that the interface does not define. The training data and the calibration target contain no such field. The calibration term pushes the probability of the canonical no-op string down within the first five steps, after which its loss is zero, while invalid no-ops in development episodes grow fivefold between steps 50 and 150. With calibration, OPD-R-avg's no-ops are valid but just as frequent in failed episodes, mostly as an open command to an open gripper. Without it, the canonical all-zero string keeps a log-probability near $-10$ during training, against $-60$ to $-85$ with calibration, and 81\% and 76\% of the turns in failed episodes change nothing; 59\% and 49\% of failed episodes end with three or more all-zero actions in a row. The stall is therefore a property of reverse-KL distillation itself, which calibration only turns into a milder open-gripper stall; the monitor's backtrack counter grows by one at every turn the arm stands still, so it fires within four turns of a stall. The two stage-2 ablations confirm this directly: replacing reverse KL with hard-label cross-entropy on the same on-policy states (On-policy SFT) virtually eliminates stalls (0.6\% and 0.8\% pure-zero turns in failed episodes on held-out LIBERO and LIBERO-Plus; 0 and 1 episodes with three or more consecutive pure-zero turns), whereas removing stage-1 replay from OPD-R-avg worsens them (89.7\% and 87.6\% pure-zero turns in failed episodes; 189 and 386 stuck episodes). OPD-F, without calibration, writes the canonical no-op occasionally and recovers from it. The deliberate mode's 2.3\% of aborted episodes are all reasoning cut off at the token limit.

\begin{table}[h]
\centering
\caption{Invalid actions and stalls. Aborted: of 1{,}760 episodes; no-op turns: of turns in failed episodes (one run each); stuck: episodes with three or more no-op turns in a row, held-out / Plus, of 1{,}800 / 1{,}680 (three runs; OPD-R: one run, 600 / 560).}
\label{tab:noop}
\footnotesize
\snTablePad{4}
\begin{tabular}{lccc}
\toprule
\rowcolor{snHeader}
Habit & Aborted (\%) & No-op turns (\%) & Stuck \\
\midrule
E1 & 0.1 & 2.6 / 2.1 & 1 / 2 \\
SFT+ & 0.5 & 2.2 / 1.7 & 1 / 1 \\
OPD-F & 0.0 & 3.2 / 2.8 & 3 / 3 \\
OPD-R ($K{=}1$) & 29.5 & 7.7 / 7.2 & 0 / 0 \\
\rowcolor{snFocus}
OPD-R-avg ($K{=}4$) & 0.0 & 81.1 / 75.8 & 177 / 304 \\
OPD-R-avg$^*$ (+ calibration) & 0.1 & 27.6 / 25.1 & 132 / 260 \\
\bottomrule
\end{tabular}
\end{table}

\textbf{The calibration ablation.} Over three runs each, OPD-R-avg succeeds more often than its calibrated variant on all five benchmarks: by 1.4, 2.4, 6.1, 7.0, and 0.5 points on held-out LIBERO, LIBERO-Plus, LIBERO-Pro, LIBERO-Long, and the counterfactual goals. Only the LIBERO-Pro difference is significant ($[2.9, 9.3]$, Holm $p<10^{-3}$ among the five); LIBERO-Plus and LIBERO-Long reach $p=0.02$ before correction. Both put the object on the stove in the captured goals as often (83.3\% against 80.8\%, $p=0.58$).

\textbf{How stalls arise.} Under-trained reverse-KL distillation without calibration, started from weaker habits, collapses into canonical no-ops: the robot stops, often while holding the object. Four effects explain why. (1) Actions are sparse end-effector deltas, and 62\% of a habit's all-zero actions at stalled states match the teacher's action on at least six of seven fields, so token-level scoring makes a stall cheap. (2) At stalled states the teacher puts 39\% of the first digit on its preferred non-zero value and 10\% on zero, but habits spread their non-zero mass, so zero becomes their single most likely digit (about 61\% for E1). (3) Scored after a prefix of zeros, the teacher itself raises zero to 25\%, and reverse KL sharpens the habit toward it. (4) Stalls feed on themselves: after one, two, and three or more all-zero actions, the rate of another is 23, 63, and 90\% for E1, 18, 54, and 67\% for Hybrid SFT, and 35, 67, and 84\% for a reverse-KL model. Removing the action history lowers the all-zero rate at stalled states from 29\% to 7\% for Hybrid SFT and from 46\% to 15\% for the reverse-KL model, but the non-zero actions that replace the stalls have the teacher's sign on the main axis only 19--26\% of the time, against 71\% at normal states: at a stall the habit does not know how to move.

\textbf{Earlier configuration and calibration of confidence.} Trained for 50 steps at learning rate $10^{-5}$ with replay weighted four times the distillation term, OPD did not change held-out success (79.0\% and 76.7\% for reverse and forward KL, against 79.0\% for SFT+), and its distillation loss did not decrease. Neither variant made the habit's confidence a better predictor of disagreement with the teacher (\cref{tab:calib}).

\begin{table}[h]
\centering
\caption{Change in AUROC relative to E1 for predicting disagreement with D0 on 185 states (95\% CI). The 50-step configuration applies to the Stage~2 variants. Hybrid SFT is the Stage~1 baseline from \cref{app:stage1}.}
\label{tab:calib}
\footnotesize
\snTablePad{4}
\begin{tabular}{lccc}
\toprule
\rowcolor{snHeader}
Model & Mean digit log-prob & First-digit entropy & Logistic regression \\
\midrule
SFT+ & $-$0.014 [$-$0.057, 0.030] & +0.002 [$-$0.046, 0.050] & $-$0.037 [$-$0.078, 0.002] \\
\rowcolor{snBand}
OPD-R & $-$0.000 [$-$0.043, 0.044] & $-$0.013 [$-$0.078, 0.045] & $-$0.025 [$-$0.067, 0.015] \\
OPD-F & +0.001 [$-$0.050, 0.048] & +0.030 [$-$0.012, 0.072] & $-$0.011 [$-$0.054, 0.028] \\
\rowcolor{snBand}
Hybrid SFT & $-$0.028 [$-$0.081, 0.024] & $-$0.004 [$-$0.056, 0.049] & $-$0.045 [$-$0.105, 0.013] \\
\bottomrule
\end{tabular}
\end{table}

\section{The Deliberate Mode with Shared Weights}
\label{app:delib}\label{sec:delib}
\textbf{Consolidation shortens the reasoning of shared weights.} With E1's adapter on, the deliberate mode reasons 241 instead of 713 tokens per turn at the median without losing success on held-out LIBERO, but loses it on LIBERO-Long, which the adapter never saw (36\% against 42\%). On 400 fixed states the adapter shortens reasoning as much on unpracticed states as on practiced ones, so it biases the model toward thinking less rather than absorbing practiced reasoning (\cref{tab:sharedweights} and below); hence the deliberate mode stays on the base weights.

\Cref{tab:sharedweights} runs the deliberate mode with an adapter on. On familiar suites, E1's adapter cuts the median reasoning per turn by about two thirds without lowering success; the cut per episode is smaller (38\%) because a few long turns and episodes remain long and episodes take one to two more turns. On LIBERO-Long, which the adapter never saw, it lowers success. After practice on LIBERO-Long, the deliberate mode with the E1+Long adapter succeeds in 45\% of the 100 evaluation episodes, against 51\% with the base weights ($p=0.39$) and 31\% with E1's adapter ($p=0.009$), at 56k instead of 96k reasoning tokens per episode, and no better than the habit alone.

\textbf{Is practiced reasoning internalized?} If the adapter had absorbed the reasoning of practiced situations, it would shorten reasoning more on practiced states than on others. On 400 fixed states from deliberate-mode episodes (held-out LIBERO, its two unpracticed tasks, practiced and unpracticed LIBERO-Long tasks, and the counterfactual goals), we let the base weights, E1's adapter, and the E1+Long adapter reason once from the same context, twice each. Regressing the log ratio of adapter to base reasoning length on whether the state was practiced, controlling for the base length, the turn, and whether the episode succeeded, gives coefficients of $-0.11$ $[-0.31, 0.08]$ for E1 and $-0.09$ $[-0.28, 0.07]$ for E1+Long, with bootstrap CIs clustered by episode. The difference-in-differences between the two adapters on LIBERO-Long against the other states is not significant either. By the criterion we fixed in advance, the adapter shortens reasoning everywhere: it biases the model toward thinking less, and what consolidation moves into the weights is the outcome of practiced reasoning, not the reasoning. This does not contradict reports that reasoning can be internalized when it is supervised: SPAR trains with a short kinematic reasoning trace and finds that this improves execution without reasoning~\cite{spar}, whereas our habit sees only the deliberate mode's actions. Its thinking mode also leads before reinforcement learning, by 11.4 points on LIBERO-Long and 5.1 on LIBERO-Pro, and the gap closes only after reinforcement learning on these suites, as with our practice results (\cref{sec:practice}). Supervising condensed reasoning from the deliberate mode is a natural extension.

\begin{table}[h]
\centering
\caption{The deliberate mode with base weights or an adapter. Tokens: median per turn, mean per episode.}
\label{tab:sharedweights}
\footnotesize
\snTablePad{5}
\begin{tabular}{llccc}
\toprule
\rowcolor{snHeader}
Episodes & Weights & Success (\%) & Tokens/turn & Tokens/episode \\
\midrule
Held-out LIBERO (150) & base & 84.0 & 713 & 25.6k \\
 & E1 adapter & 85.3 & 241 & 15.9k \\
\rowcolor{snBand}
\quad spatial (50) & base / E1 & 88.0 / 88.0 & 501 / 186 & 12.7k / 7.8k \\
\rowcolor{snBand}
\quad object (50) & base / E1 & 98.0 / 98.0 & 429 / 154 & 14.3k / 4.7k \\
\rowcolor{snBand}
\quad goal (50) & base / E1 & 66.0 / 70.0 & 2{,}107 / 826 & 49.8k / 35.2k \\
LIBERO-Long (50) & base & 42 & 1{,}481 & 109.1k \\
 & E1 adapter & 36 & 730 & 88.1k \\
\bottomrule
\end{tabular}
\end{table}

\begin{figure*}[t]
  \centering
  \includegraphics[width=\textwidth]{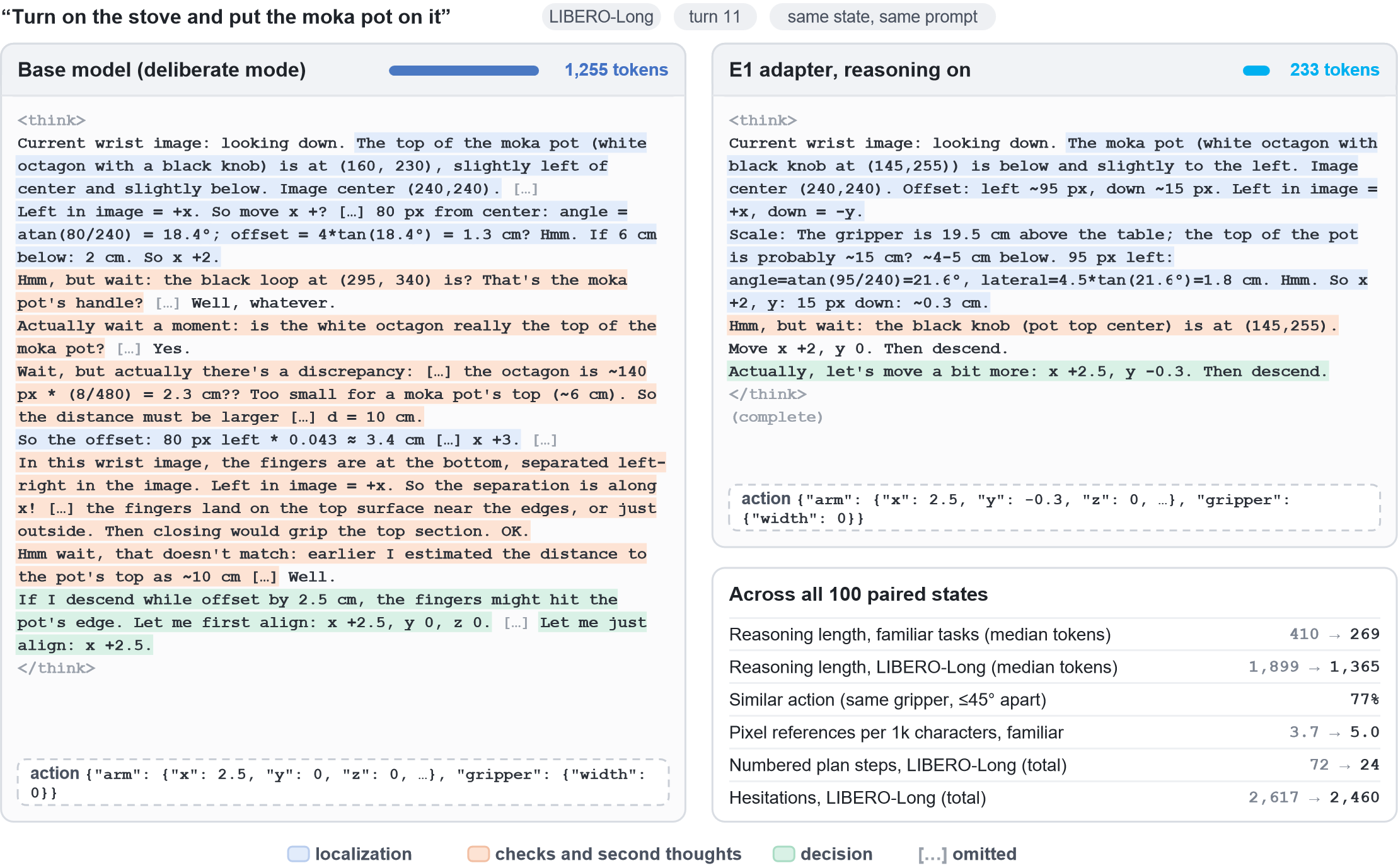}
  \caption{Reasoning of the base model and of E1's weights with reasoning on, on the same LIBERO-Long state (turn 11). The base model's reasoning is abridged; highlights are ours. Both choose the same move, but only the base model checks the object's identity, the scale, and the grasp. Bottom right: all 100 paired states.}
  \label{fig:cotpair}
\end{figure*}

\paragraph{What shorter reasoning leaves out.}
We compared the reasoning of the base model and of E1's weights with reasoning on, on the same 100 states (50 from held-out LIBERO across 30 tasks, 50 from LIBERO-Long across its 10 tasks; same prompt, no truncation). With the adapter, reasoning is 34\% shorter at the median on familiar tasks (410 to 269 tokens) and 28\% shorter on LIBERO-Long (1{,}899 to 1{,}365), and in 77\% of states the two choose a similar action (the same gripper command and arm displacements within 45\textdegree; median difference 2.5\,cm). The shorter reasoning follows the same course: 12\% of its four-word sequences also occur in the base model's reasoning on the same state, against 3\% for the base model's reasoning on another state of the same task. Because a sentence-level classifier agreed only moderately with manual labels ($\kappa=0.50$ on 50 held-out sentences), we count fixed lexical markers instead.\footnote{Hesitations: \emph{wait}, \emph{hmm}, \emph{actually}, and sentences starting with \emph{no}; pixel references: image coordinate pairs and \emph{px}/\emph{pixel}; plan steps: numbered lines, \emph{Step k}, \emph{Plan}; axis mappings: phrases equating an image direction with a signed robot axis, such as \emph{left = +y}.} On familiar tasks, hesitations and questions shrink in proportion to length, while pixel references and numbers become denser (3.7 to 5.0 pixel references per thousand characters, $p<0.001$, Wilcoxon). On LIBERO-Long, the adapter drops explicit multi-step plans (72 to 24 numbered steps across the 50 states, $p=0.04$) and statements of how image directions map to the robot's axes (569 to 391, $p=0.04$), while hesitations do not change. \cref{fig:cotpair} shows a typical pair: both versions localize the moka pot from its pixel offset and choose the same move, but only the base model checks the object's identity, the scale, and how the fingers will straddle it. Such checks matter most on long, unpracticed tasks, where E1's weights with reasoning on succeed less often than the base model (\cref{tab:sharedweights}).

\section{E1 and the Deliberate Mode Are Not Complementary}
\label{app:noise}
Two runs of the deliberate mode disagree on 9.3\% of the 300 held-out states, and at least one of them succeeds on 88.3\%. Pairing one run of E1 with one run of the deliberate mode solves 86.3\% (McNemar against two deliberate runs, $p=0.07$; with the other seed, 87.7\%, $p=0.69$). Choosing the better mode per state would therefore not exceed the deliberate mode run twice.

\section{LIBERO-Pro and CF-Goals}
\label{app:pro}
\Cref{tab:pro} breaks down LIBERO-Pro by perturbation type on the same 300 episodes for all policies. The official $\pi_{0.5}$ LIBERO checkpoint~\cite{pi05}, trained on human demonstrations and given the same instructions as our agent, is 23.0 points better than the deliberate mode under changed wording and appearance, 33.2 points worse under swapped positions and changed tasks, and 14.4 points worse overall ($[-20.9, -7.9]$, $p<10^{-4}$), level with OPD-R-avg ($-2.9$ points, $p=0.50$). $\pi_{0.5}$-SFT, trained on our agent's practice instead (\cref{app:training}), loses most under the same two changes. Over three runs, the official checkpoint succeeds in 98.3\% of held-out LIBERO and 86.6\% of LIBERO-Plus episodes, against 83.7\% and 64.5\% for the deliberate mode and 71.2\% and 52.4\% for $\pi_{0.5}$-SFT. On the counterfactual goals it succeeds in 35.2\%, 12.8 points below the deliberate mode ($[-20.5, -5.2]$) and level with OPD-R-avg and $\pi_{0.5}$-SFT; it opens the top drawer in 77\% of episodes but fails both captured goals (\cref{tab:spar}). \Cref{tab:goals} lists the counterfactual goals with the habit and with the persistent policy under two triggers; the timeout is reported by goal group in \cref{sec:think}.

\begin{table}[h]
\centering
\caption{LIBERO-Pro success (\%) by perturbation type (language and object 50 episodes each, swap and task 100 each). Means of three runs; D0 and OPD-F + persistent: one run.}
\label{tab:pro}
\footnotesize
\snTablePad{8}
\begin{tabular}{lccccccc}
\toprule
\rowcolor{snHeader}
Policy & Language & Object & Swap & Task & Lang.+obj. & Swap+task & All \\
\midrule
$\pi_{0.5}$, LIBERO checkpoint & \textbf{96.0} & \textbf{94.0} & 24.0 & 25.7 & \textbf{95.0} & 24.8 & 48.2 \\
\rowcolor{snBand}
$\pi_{0.5}$-SFT & 59.3 & 53.3 & 7.0 & 12.3 & 56.3 & 9.7 & 25.2 \\
D0 & 74.0 & 70.0 & \textbf{54.0} & \textbf{62.0} & 72.0 & \textbf{58.0} & \textbf{62.7} \\
\rowcolor{snBand}
E1 & 63.3 & 61.3 & 33.7 & 29.3 & 62.3 & 31.5 & 41.8 \\
SFT+ & 68.0 & 62.0 & 39.0 & 29.7 & 65.0 & 34.3 & 44.6 \\
\rowcolor{snFocus}
OPD-R-avg & 71.3 & 63.3 & 40.0 & 46.0 & 67.3 & 43.0 & 51.1 \\
OPD-R-avg$^*$ (+ calibration) & 70.0 & 63.3 & 36.0 & 32.3 & 66.7 & 34.2 & 45.0 \\
\rowcolor{snBand}
OPD-F & 68.0 & 59.3 & 42.3 & 40.7 & 63.7 & 41.5 & 48.9 \\
OPD-F + persistent & 66.0 & 60.0 & 50.0 & 44.0 & 63.0 & 47.0 & 52.3 \\
\bottomrule
\end{tabular}
\end{table}

\begin{table}[h]
\centering
\caption{CF-Goals: success (\%) of E1 (mean of three runs) and of the persistent policy triggered by the monitor or at random (one run of 20 episodes per goal each).}
\label{tab:goals}
\footnotesize
\snTablePad{5}
\begin{tabular}{llccc}
\toprule
\rowcolor{snHeader}
Group & Goal & E1 & Monitor & Random \\
\midrule
Mostly solved & cream cheese on the plate & 76.7 & 85 & 75 \\
 & cream cheese on the cabinet & 70.0 & 75 & 65 \\
 & cream cheese on the stove & 66.7 & 85 & 60 \\
 & wine bottle on the plate & 23.3 & 25 & 20 \\
 & wine bottle on the stove & 53.3 & 75 & 55 \\
\rowcolor{snBand}
Captured & cream cheese in front of the stove & 3.3 & 15 & 25 \\
\rowcolor{snBand}
 & bowl in front of the stove & 0.0 & 30 & 25 \\
Drawer & open the top drawer & 0.0 & 0 & 10 \\
 & open the bottom drawer & 0.0 & 0 & 0 \\
 & cream cheese into the top drawer & 0.0 & 0 & 0 \\
\midrule
\rowcolor{snBand}
All goals & & 29.3 & 39.0 & 33.5 \\
\bottomrule
\end{tabular}
\end{table}

\textbf{Capture under exact replay.} Whether an object was ever on the stove is read from the simulator by replaying each episode's executed actions in a fresh environment with the evaluation seed and the evaluation's initial gripper-opening steps; replayed states match the logged ones to within 0.1\,cm. An earlier replay that reused environments and skipped these steps missed many of the cream cheese placements; all capture numbers in the paper use the exact replay (\cref{tab:capture}). VLAs are captured as well. $\pi_{0.5}$-SFT, trained on the same practice as our habits, puts the object on the stove in 90\% of episodes. The official checkpoint, trained on human demonstrations, rarely puts the cream cheese on the stove, but in 58 of 60 episodes it puts it in the bowl, completing the practiced LIBERO-Goal task ``put the cream cheese in the bowl''; with the bowl it completes ``put the bowl on the stove'' in all 60. It is captured by whole practiced tasks, whereas the habits, trained on the agent's practice, also absorb practiced destinations.

\begin{table}[h]
\centering
\caption{Episodes that ever put the object on the stove (\%) on the two captured goals, exact replay.}
\label{tab:capture}
\footnotesize
\snTablePad{5}
\begin{tabular}{lcccc}
\toprule
\rowcolor{snHeader}
Policy & Runs & Cream cheese & Bowl & Both \\
\midrule
D0 & 1 & 10.0 & 5.0 & 7.5 \\
\rowcolor{snBand}
E1, reasoning on & 1 & -- & 30.0 & -- \\
E1 (two sets of runs) & 3 + 3 & 20.0 / 26.7 & 61.7 / 68.3 & 40.8 / 47.5 \\
\rowcolor{snBand}
SFT+ & 3 & 38.3 & 85.0 & 61.7 \\
OPD-R & 3 & 56.7 & 95.0 & 75.8 \\
\rowcolor{snFocus}
OPD-R-avg & 3 & 66.7 & 100.0 & 83.3 \\
OPD-R-avg$^*$ (+ calibration) & 3 & 63.3 & 98.3 & 80.8 \\
\rowcolor{snBand}
OPD-F & 3 & 66.7 & 93.3 & 80.0 \\
E1, first-turn plan & 1 & 70.0 & 95.0 & 82.5 \\
\rowcolor{snBand}
E1 + persistent & 1 & 45.0 & 60.0 & 52.5 \\
SPAR, non-thinking & 1 & 20.0 & 70.0 & 45.0 \\
\rowcolor{snBand}
SPAR, short reasoning & 1 & 45.0 & 75.0 & 60.0 \\
$\pi_{0.5}$-SFT & 3 & 83.3 & 96.7 & 90.0 \\
\rowcolor{snBand}
$\pi_{0.5}$, LIBERO checkpoint$^{a}$ & 3 & 3.3 & 100.0 & 51.7 \\
\bottomrule
\multicolumn{5}{@{}l}{\scriptsize $^{a}$Puts the cream cheese in the bowl in 58 of 60 episodes.}
\end{tabular}
\end{table}

\textbf{SPAR on CF-Goals.} We evaluate the public SPAR-9B checkpoints trained with reinforcement learning on LIBERO~\cite{spar}, in the non-thinking and the short-reasoning mode, with greedy decoding as released. Through our interface they reproduce their LIBERO-Goal results (97\% and 99\% of 100 episodes; the short-reasoning mode needs its earlier reasoning kept in the history, as in SPAR's training). On the 200 counterfactual episodes the non-thinking mode succeeds in 69.5\% and the short-reasoning mode in 66.5\% ($p=0.29$); sampled at temperature 1.0, they reach 71.5\% and 70.8\%. Against the deliberate mode on all 200 episodes, the non-thinking mode is 21.5 points better ($[13.5, 29.5]$, Holm $p<10^{-5}$) and the short-reasoning mode 18.5 points, all of it on the drawer goals, which PEAR's agent almost never completes in either mode (80\% against 3\%); on the seven goals without drawers the two are level (65.0\% and 67.1\%, $p=0.71$). Both modes fail both captured goals (\cref{tab:spar}). Replayed on the non-thinking mode, our frozen monitor catches all of its failures, and the episodes it does not flag all succeed, but it fires on 78.5\% of episodes: SPAR's smaller steps accumulate backtracks, so the thresholds depend on the action granularity of the agent they were fit on.

\begin{table}[h]
\centering
\caption{Success (\%) per counterfactual goal: SPAR's two modes, the official $\pi_{0.5}$ LIBERO checkpoint, $\pi_{0.5}$-SFT, E1, and OPD-R-avg (means of three runs), OPD-R-avg$^*$ (+ calibration, one run), and D0.}
\label{tab:spar}
\footnotesize
\setlength{\tabcolsep}{2.3pt}
\snTablePad{10}
\begin{tabular}{llcccccccc}
\toprule
 & & \multicolumn{2}{c}{SPAR-9B} & \multicolumn{2}{c}{$\pi_{0.5}$} & & & & \\
\cmidrule(lr){3-4}\cmidrule(lr){5-6}
\rowcolor{snHeader}
Group & Goal & Non-thinking & Short reasoning & LIBERO & SFT & E1 & OPD-R-avg & OPD-R-avg$^*$ & D0 \\
\midrule
Mostly solved & cream cheese on the plate & 100 & 100 & 20.0 & 76.7 & 76.7 & 80.0 & 85 & 100 \\
 & cream cheese on the cabinet & 100 & 100 & 85.0 & 88.3 & 70.0 & 71.7 & 65 & 95 \\
 & cream cheese on the stove & 100 & 100 & 25.0 & 90.0 & 66.7 & 88.3 & 75 & 100 \\
 & wine bottle on the plate & 100 & 100 & 51.7 & 21.7 & 23.3 & 25.0 & 5 & 40 \\
 & wine bottle on the stove & 55 & 35 & 93.3 & 56.7 & 53.3 & 65.0 & 80 & 95 \\
\rowcolor{snBand}
Captured & cream cheese in front of the stove & 0 & 0 & 0.0 & 1.7 & 3.3 & 5.0 & 10 & 20 \\
\rowcolor{snBand}
 & bowl in front of the stove & 0 & 5 & 0.0 & 0.0 & 0.0 & 0.0 & 0 & 20 \\
Drawer & open the top drawer & 100 & 100 & 76.7 & 5.0 & 0.0 & 0.0 & 0 & 10 \\
 & open the bottom drawer & 40 & 25 & 0.0 & 0.0 & 0.0 & 0.0 & 0 & 0 \\
 & cream cheese into the top drawer & 100 & 100 & 0.0 & 0.0 & 0.0 & 0.0 & 0 & 0 \\
\bottomrule
\end{tabular}
\end{table}

\textbf{Failures on the recombined goals.} On the five goals without drawers that do not capture the habit, we classify every failed episode by exact replay (three runs each). OPD-R-avg fails 102 of 300 episodes against E1's 126, and the difference is in execution: drops after a grasp fall from 37 to 16, missed grasps from 27 to 19, and episodes that run out of turns while holding the object from 26 to 16. The wine bottle on the plate is hard for every mode: the deliberate mode fails 12 of 20 without ever dropping or misplacing the bottle, which tips over or rests off the plate's center. $\pi_{0.5}$-SFT succeeds in 66.7\% of these episodes in its first three runs and 58.7\% in three more with identical settings, 62.7\% in all, between E1 and OPD-R-avg and significantly different from neither; its lead over E1 is on placing the cream cheese on the cabinet and the stove (\cref{tab:spar}). Of its 124 failures in the three runs that log actions, 44 are drops after a grasp, 41 run out of turns, 27 place the object without meeting the goal, 9 miss the grasp, and 3 misplace it; it never releases the wine bottle over the bowl.

\textbf{Destination capture on a recombined goal.} Asked to put the wine bottle on the plate, OPD-R-avg carries it straight to the bowl, a practiced destination, and releases it there in 8 of 60 episodes (E1 1 of 60, the deliberate mode 0 of 20); in every case the bottle is released within 3.7\,cm of the bowl's center and at least 8.7\,cm from the plate's. The monitor fires in all nine, but in a third of them only on the turn after the release. With persistent escalation, no episode ends with the bottle in the bowl: when the habit puts it there after a first escalation, the monitor fires again and the deliberate mode takes it back out (one run of 20 episodes).

\textbf{Reconsolidation on CF-Goals.} \Cref{tab:recon} compares two ways of reconsolidating the successful deployments (\cref{sec:practice}): with all their turns, or with only the turns after the first escalation. With all turns, success rises on every goal group, by 14.2 points on the two captured goals ($[7.5, 21.7]$), 11.0 on the five other goals without drawers ($[4.7, 17.7]$), and 2.8 on the drawer goals (not significant); the new habit more often puts the object on the stove first (64.2\% against 40.8\% for the same E1 runs), then moves it. Keeping only the turns after the first escalation gives the same habit (39.0\% against 38.5\%, $p=0.60$) and an even deeper detour, likely because the recovery that is consolidated starts with the object already on the stove. The two differ under escalation: with the second habit, the persistent policy succeeds in 45.5\%, 6.5 points above E1 with escalation ($p=0.10$) and 3.0 above OPD-R-avg with escalation ($p=0.50$), at 30\% and 40\% fewer reasoning tokens (both $p<0.001$), and hands fewer episodes to the deliberate mode for good (56.0\% against 64.5\%, $p=0.046$). Against the deliberate mode on the same episodes, it is 2.5 points lower overall ($[-9.5, 4.5]$), 17.5 points higher on the captured goals ($[-2.5, 37.5]$), and 16.0 points lower on the other goals without drawers ($[-25.0, -7.0]$, $p=0.003$), at 48\% fewer reasoning tokens; the first combination is 5.5 points lower ($[-11.5, 0.5]$) at 29\% fewer. Escalation adds 6.5 points to the second habit ($[0.0, 13.2]$) and 4.0 to the first ($[-1.3, 9.5]$). Deployment uses trials 0--24 and 45--49 of each goal and evaluation trials 25--44, so no training turn comes from an evaluation episode. Both recipes were fixed before evaluation and train for a number of steps scaled from E1's by the number of turns (1{,}023 and 858), with no checkpoint selection; the method describes the first, and the evaluation episodes were not used to choose between them.

\begin{table}[h]
\centering
\caption{Reconsolidation on CF-Goals: success (\%) of the habit (mean of three runs) and of the habit with persistent escalation (one run of 200 episodes). E1: the runs paired with the new habits; D0: the deliberate mode alone.}
\label{tab:recon}
\footnotesize
\snTablePad{5}
\begin{tabular}{lcccc}
\toprule
\rowcolor{snHeader}
 & E1 & All turns & After first escalation & D0 \\
\midrule
\rowcolor{snBand}
Habit & 29.3 & 38.5 & 39.0 & 48.0 \\
\quad captured goals & 1.7 & 15.8 & 20.0 & 20.0 \\
\quad other goals without drawers & 58.0 & 69.0 & 66.3 & 86.0 \\
\quad drawer goals & 0.0 & 2.8 & 6.1 & 3.3 \\
\quad object ever on the stove (captured goals) & 40.8 & 64.2 & 75.8 & 7.5 \\
Held-out LIBERO (600) & 78.3 & 78.4 & 78.0 & 83.7 \\
\midrule
\rowcolor{snBand}
With persistent escalation & 39.0 & 42.5 & 45.5 & -- \\
\quad captured goals & 22.5 & 22.5 & 37.5 & -- \\
\quad other goals without drawers & 69.0 & 75.0 & 70.0 & -- \\
\quad drawer goals & 0.0 & 1.7 & 10.0 & -- \\
\quad handed to the deliberate mode for good & 64.5 & 60.5 & 56.0 & -- \\
\quad reasoning tokens per episode (k) & 60.6 & 57.5 & 42.6 & 81.4 \\
\bottomrule
\end{tabular}
\end{table}

\clearpage
\section{RoboDojo}
\label{app:robodojo}
\begin{table}[!h]
\centering
\caption{RoboDojo (55 held-out layouts per task): success (\%) of the habit and of economy escalation by successful practice episodes per task (0: the base without reasoning), and the share of episodes in which the frozen monitor fires (\%).}
\label{tab:robodojo}
\footnotesize
\snTablePad{7}
\begin{tabular}{llccccc}
\toprule
\rowcolor{snHeader}
Task & & 0 & 10 & 20 & 40 & D0 \\
\midrule
Align blocks & habit & 3.6 & 34.5 & 50.9 & 54.5 & 80.0 \\
 & economy & 10.9 & 41.8 & 50.9 & 70.9 & -- \\
 & monitor fires & 100.0 & 100.0 & 98.2 & 100.0 & 100.0 \\
\rowcolor{snBand}
General pick-up & habit & 3.6 & 10.9 & 20.0 & 27.3 & 61.8 \\
\rowcolor{snBand}
 & economy & 9.1 & 12.7 & 25.5 & 29.1 & -- \\
\rowcolor{snBand}
 & monitor fires & 92.7 & 92.7 & 85.5 & 87.3 & 69.1 \\
Both & habit & 3.6 & 22.7 & 35.5 & 40.9 & 70.9 \\
 & economy & 10.0 & 27.3 & 38.2 & 50.0 & -- \\
 & monitor fires & 96.4 & 96.4 & 91.8 & 93.6 & 84.5 \\
\bottomrule
\end{tabular}
\end{table}

Economy escalation spends 6.7k reasoning tokens per episode at 40 practice episodes, against 49.0k for the deliberate mode. Its gain over the habit is not significant at any practice level (largest: $+9.1$ points at 40, $[-1.8, 20.0]$, $p=0.13$).

\begin{figure*}[t]
  \centering
  \includegraphics[width=\textwidth]{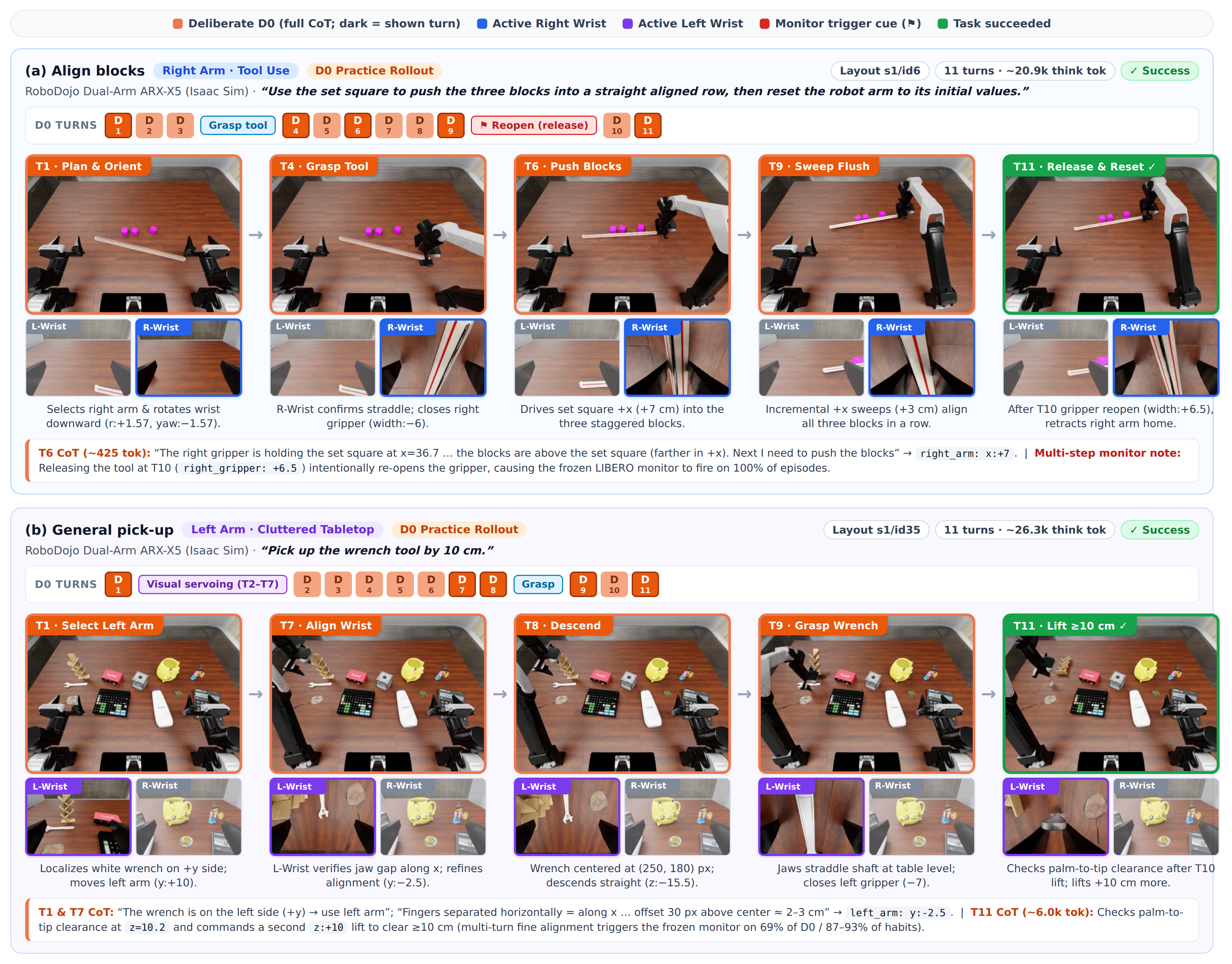}
  \caption{Qualitative deliberate-mode (\textsc{D0}) practice trajectories on RoboDojo (dual-arm ARX-X5 in
  Isaac~Sim), showing synchronized head and dual-wrist views with the active arm highlighted.
  \textbf{(a)~Align blocks} (layout \texttt{s1/id6}, right arm, 11 turns, ${\sim}20.9\mathrm{k}$ reasoning
  tokens):
  grasping the set square, sweeping all three blocks into a straight row, and intentionally re-opening the
  gripper
  at turn~10 to release the tool before resetting (explaining why the frozen LIBERO monitor fires on 100\% of
  \textsc{D0} episodes in \cref{tab:robodojo}).
  \textbf{(b)~General pick-up} (layout \texttt{s1/id35}, left arm, 11 turns, ${\sim}26.3\mathrm{k}$ reasoning
  tokens): selecting the left arm in a cluttered tabletop scene, aligning the jaws via the left wrist camera
  (turns~2--7), grasping the wrench, and verifying lift clearance to clear ${\ge}10\,\mathrm{cm}$.}
  \label{fig:robodojo_rollouts}
\end{figure*}

\paragraph{Qualitative rollouts and cross-embodiment monitor behavior.}
\Cref{fig:robodojo_rollouts} visualizes successful deliberate-mode (\textsc{D0}) practice trajectories on the
dual-arm ARX-X5 robot in Isaac~Sim across all three synchronized camera views (head, left wrist, and right
wrist).
The two tasks exercise distinct bimanual capabilities and directly explain the monitor behavior reported in
\cref{tab:robodojo} and \cref{app:triggers}.
In \emph{Align blocks} (\cref{fig:robodojo_rollouts}a), the agent selects the right arm to grasp the set square,
executes sequential $+x$ sweeps to flush-align the three scattered blocks, intentionally re-opens the gripper at
turn~10 to release the tool, and retracts to its initial pose; because the frozen LIBERO monitor triggers on any
post-grasp re-opening, it fires on virtually every episode (98.2--100\%) regardless of policy quality.
In \emph{General pick-up} (\cref{fig:robodojo_rollouts}b), the agent localizes the target wrench in clutter,
selects the left arm, performs multi-turn wrist-camera visual servoing (turns~2--7) to align jaw orientation and
grasp center before descending, and verifies palm-to-tip clearance to lift the object above the $10\,\mathrm{cm}$
threshold; these fine corrective adjustments trigger the frozen backtrack/oscillation monitor on 69.1\% of
\textsc{D0} episodes and 85.5--92.7\% of habit episodes.

\section{Real Robots}
\label{app:real}

\paragraph{Robots, cameras, and controller.}
We evaluate on two real-robot platforms: a single-arm Franka Panda and a dual-arm humanoid AgiBot~G2 (\texttt{G2\_t2v2\_crsB}) equipped with 7-DoF arms
and parallel-jaw \texttt{ctek90d} grippers ($10.0\,\mathrm{cm}$ max opening; fingertip pinch center / TCP offset
$18.5\,\mathrm{cm}$ ahead of the wrist flange in \texttt{base\_link}).
On AgiBot~G2, the head, waist, and left arm stay fixed during manipulation---with the left wrist camera serving
as an orthogonal side-view observer---while the right arm and right gripper execute the task.
Three synchronized upright RGB views (\texttt{head}, \texttt{hand\_left}, \texttt{hand\_right}) are resized to
$512\times 512$ (JPEG quality~92 with UUID multimodal image caching) for VLM policies (\textsc{D0}, \textsc{H0},
\textsc{E1}), and letterboxed to $224\times 224$ at $10\,\mathrm{Hz}$ for $\pi_{0.5}$-SFT.
For VLM policies, relative fingertip Cartesian deltas $(\Delta x,\Delta y,\Delta z)$ (cm) and extrinsic
fixed-axis RPY deltas $(\Delta\mathrm{roll},\Delta\mathrm{pitch},\Delta\mathrm{yaw})$ (rad; locked to zero for
\textit{Block} and unlocked up to $\pm 0.5\,\mathrm{rad/turn}$ for \textit{Soda Can}) are solved via 7-DoF IK and
executed at $30\,\mathrm{Hz}$ under a $2.0\,\mathrm{cm/s}$ Cartesian speed cap, a tabletop floor
$z_{\min}=75.0\,\mathrm{cm}$, joint-limit margins of $0.06\,\mathrm{rad}$ ($|j_5|\le 2.60\,\mathrm{rad}$), and
compliant soft-grasp presets ($3.2\,\mathrm{cm}$ for the $5\,\mathrm{cm}$ block; $5.0\,\mathrm{cm}$ for the
$6\,\mathrm{cm}$ soda can).

\paragraph{Practice episodes and per-task consolidation.}
We train \textbf{one adapter per task} on identical sets of successful autonomous practice episodes collected on
each platform.
On AgiBot~G2, \textit{Block} uses $30$ successful episodes and \textit{Soda Can} uses $10$ successful episodes; on Franka, Bowl and Sponge each use 20 successful episodes.
Before VLM consolidation, target actions are aligned to the hardware-executed trajectory (left arm zeroed, $z$
clamped to $z_{\min}$, and RPY zeroed for \textit{Block} or clipped to $\pm 0.5\,\mathrm{rad}$ for \textit{Soda
Can}).

\paragraph{Training hyperparameters (\textsc{E1} vs.\ $\pi_{0.5}$-SFT).}
Table~\ref{tab:real_hparams} summarizes all training hyperparameters on AgiBot~G2.
For \textbf{\textsc{E1} (Ours)}, we fine-tune \texttt{Qwen3.8-27B-PEAR} in BF16 with LoRA ($r=64$, $\alpha=32$,
dropout $0.0$) applied to all language-model linear projections (\texttt{q/k/v/o\_proj},
\texttt{gate/up/down\_proj}, \texttt{in\_proj\_\{qkv,z,a,b\}}, \texttt{out\_proj}; $466.9\mathrm{M}$ trainable
parameters, $1.68\%$ of $27.8\mathrm{B}$, vision encoder and projector frozen), using an empty thinking prefix
(\texttt{<think></think>}) and supervising strictly on action-block completion tokens.
Training uses AdamW ($\mathrm{lr}=1\times 10^{-4}$, $\beta=(0.9,0.95)$, weight decay $0.1$), cosine decay,
effective batch size $16$ across $2\times\mathrm{H200}$ GPUs ($\mathrm{max\_length}=32{,}768$): $300$ steps
($7.9$ epochs, $6$ warmup steps, $3.91\,\mathrm{h}$, final loss $0.0128$) for \textit{Block} and $150$ steps
($16.3$ epochs, $5$ warmup steps, $2.20\,\mathrm{h}$, final loss $0.0011$) for \textit{Soda Can}.
For \textbf{$\pi_{0.5}$-SFT}, we perform full-parameter BF16 SFT of \texttt{lerobot/pi05\_base} (PaliGemma-2B
backbone + Gemma-300M flow-matching action expert) on the custom 16-DoF joint interface
$q_{16}=[\text{left\_arm}(7), \text{right\_arm}(7), \text{left\_grip}(1), \text{right\_grip}(1)]$ (zero-padded to
$\mathrm{max\_dim}=32$), predicting $50$-step $10\,\mathrm{Hz}$ joint-position chunks normalized via per-task
$[q_{01}, q_{99}]$ quantile scaling to $[-1,1]$ with 256-bin discretized state tokens
(\texttt{max\_token\_len}$=200$).
Training uses AdamW ($\mathrm{lr}=2.5\times 10^{-5}\to 2.5\times 10^{-6}$, weight decay $0.01$, grad clip $1.0$),
cosine decay, and effective batch size $32$ on $4\times\mathrm{A800}$-80GB GPUs: $6{,}200$ steps ($12.2$ epochs,
$200$ warmup steps, $2.91\,\mathrm{h}$, final loss $0.0032$) for \textit{Block} and $3{,}000$ steps ($23.9$
epochs, $100$ warmup steps, $1.39\,\mathrm{h}$, final loss $0.0041$) for \textit{Soda Can}.

\begin{table}[h]
\centering
\caption{Training hyperparameters on AgiBot~G2 for \textsc{E1} (LoRA SFT) and $\pi_{0.5}$-SFT (full SFT) across
\textit{Block} and \textit{Soda Can}.}
\label{tab:real_hparams}
\footnotesize
\setlength{\tabcolsep}{4pt}
\snTablePad{3}
\begin{tabular}{lcc}
\toprule
\rowcolor{snHeader}
Hyperparameter & \textsc{E1} (Ours) & $\pi_{0.5}$-SFT \\
\midrule
Base model & \texttt{Qwen3.8-27B-PEAR} & \texttt{lerobot/pi05\_base} \\
Adaptation / precision & LoRA ($r{=}64,\alpha{=}32$, $1.68\%$) / BF16 & Full SFT ($100\%$) / BF16 \\
Input / action interface & $3{\times}512^2$ RGB; rel.\ TCP 6-DoF + grip & $3{\times}224^2$ RGB;
$50{\times}16$-DoF joints @ $10\,\mathrm{Hz}$ \\
Dataset size (Block / Soda) & $607$ / $147$ turns & $16{,}321$ / $4{,}021$ frames \\
Optimizer & AdamW ($\beta{=}(0.9,0.95)$, wd $0.1$) & AdamW (wd $0.01$, clip $1.0$) \\
Learning rate (cosine) & $1.0\times 10^{-4} \to 0$ & $2.5\times 10^{-5} \to 2.5\times 10^{-6}$ \\
Effective batch size & $16$ ($2{\times}\mathrm{H200}$) & $32$ ($4{\times}\mathrm{A800}$) \\
Steps / warmup (Block) & $300$ ($7.9$ ep) / $6$ & $6{,}200$ ($12.2$ ep) / $200$ \\
Steps / warmup (Soda) & $150$ ($16.3$ ep) / $5$ & $3{,}000$ ($23.9$ ep) / $100$ \\
Wall-clock time (Block / Soda) & $3.91\,\mathrm{h}$ / $2.20\,\mathrm{h}$ & $2.91\,\mathrm{h}$ /
$1.39\,\mathrm{h}$ \\
Final training loss (Block / Soda) & $0.0128$ / $0.0011$ & $0.0032$ / $0.0041$ \\
\bottomrule
\end{tabular}
\end{table}

\paragraph{Trial protocol, latency parity, and safety supervision.}
All policies in Table~\ref{tab:real} are served on $1\times\mathrm{H200}$ for latency parity (\texttt{vLLM} with
prefix caching and UUID image caching at temperature $0.2$ for \textsc{E1}/\textsc{H0} and $1.0$ for \textsc{D0};
PyTorch BF16 flow-matching server for $\pi_{0.5}$-SFT).
During $\pi_{0.5}$-SFT evaluation, we execute receding-horizon chunks of $25/50$ steps ($2.5\,\mathrm{s}$ at
$10\,\mathrm{Hz}$) under the same hardware safety envelope ($0.06\,\mathrm{rad/step}$ joint-jump limiter,
$2.0\,\mathrm{cm/s}$ average Cartesian speed cap, $|j_5|\le 2.60\,\mathrm{rad}$, $z_{\min}$ guard with
$0.7\,\mathrm{cm}$ diffusion tolerance, and soft-grasp snap to $3.2\,\mathrm{cm}$ / $5.0\,\mathrm{cm}$).
For VLM policies, any malformed or out-of-schema action is intercepted with zero robot motion
(\texttt{InvalidAction} guard), and monitor thresholds are kept fixed without per-trial retuning.
Each task is evaluated over $20$ trials (max $30$ turns for VLM policies; max $25$ chunks for $\pi_{0.5}$-SFT)
under continuous human supervision with instant software-freeze e-stop (\texttt{Ctrl+C}) and automated
$8\,\mathrm{s}$ home-pose resets between trials.

\section{Neso-4B}
\label{app:neso}

To test whether habitual consolidation transfers to a smaller backbone with a different action interface (MCP
tool calls rather than RUA JSON), we evaluate Neso-4B~\cite{neso}, which is distilled from ${\sim}18\text{k}$
successful Neso-27B reinforcement-learning trajectories and further trained with RL on LIBERO-Spatial. Because
Neso-4B's Stage-5 RL targets LIBERO-Spatial and its base model fails almost completely on LIBERO-Long (1/100), we
run a focused single-suite study on LIBERO-Spatial and its corresponding OOD subsets rather than replicating the
full three-suite table.

\paragraph{Competence-in-reasoning gate.}
We first asked whether Neso-4B's competence lies in its reasoning, using a criterion fixed in advance: success
without reasoning must be at most one-third of full-reasoning success ($\le 23.7\%$), with at least 95\% valid
actions. On 100 LIBERO-Spatial episodes (trials 25--34) under Neso's official protocol, full reasoning succeeds
in 71.0\% (71/100; Neso reports 71.6\%), with 100.0\% valid actions and 275 output tokens per turn (median 156).
Neso's native switch for disabling thinking (\texttt{enable\_thinking=False}) does not remove reasoning: the
model writes plain-text reasoning after the closing tag instead (159 tokens/turn on average, median 80) and
succeeds in 22 of 24 episodes, so we do not use it. Prefilling every turn with the opening \texttt{<tool\_call>}
tag removes reasoning strictly: 0/100 episodes succeed strictly, with 98.1\% valid actions and 39 output
tokens/turn (two episodes succeeded only after a safeguard lifted the prefill at turn 250 and reasoning resumed),
passing the gate.

\paragraph{Latency decomposition.}
Under multi-worker gate evaluation, a turn took 3.98\,s of wall time with reasoning against 3.62\,s without
(1.38\,s pure model time), largely because failed zero-reasoning episodes ran to 250 turns and re-sent up to 200+
historical images per turn. Measuring 10 matched episodes on an exclusive H200 GPU (single session) isolates the
true cost: full reasoning averages 3.39\,s/turn total and 1.44\,s/turn of model time (0.53\,s prefill + 0.91\,s
decode, 221 output tokens), whereas strict zero-reasoning takes 2.19\,s/turn total and 0.91\,s/turn of model time
(0.72\,s prefill + 0.19\,s decode, 48 output tokens)---a $1.55\times$ total-turn speedup and $4.7\times$ decode 
speedup. Prefill remains the floor (0.53--0.86\,s even with SGLang's 2{,}048\,MB multimodal preprocessing cache)
because Neso re-encodes historical images across turns (54--90 images/turn).

\paragraph{Stage-1 consolidation (E1) and OOD generalization.}
Following PEAR's E1 recipe, we collected 491 full-reasoning practice episodes on non-overlapping LIBERO-Spatial
trials (0--24 and 35--49), yielding 343 successful trajectories (69.9\%, 9{,}024 action turns). We stripped all
reasoning into the strict prefilled \texttt{<tool\_call>} format (keeping action history, dropping reasoning
history) and trained a LoRA adapter ($r{=}64, \alpha{=}32, \text{lr}{=}10^{-4}$, 3.17 effective epochs, no
checkpoint selection). Across three independent runs per suite under strict zero-reasoning (\cref{tab:neso}), 
Neso-4B E1 recovers from 0.0\% to \textbf{80.0 $\pm$ 5.6\%} on held-out LIBERO-Spatial (99.8\% valid actions,
41.6 output tokens/turn, zero active reasoning leaks), exceeding full reasoning by $+9.0$\,pp (95\% CI $[+0.3,
+18.0]$, within-state permutation $p{=}0.0465$). On an exclusive H200, E1 reduces pure model latency to
\textbf{0.70\,s/turn} (0.54\,s prefill + 0.16\,s decode)---$2.04\times$ faster in model time and $5.5\times$
faster in decode than full reasoning.

On OOD subsets, E1 matches or exceeds full reasoning under surface, language, and object perturbations:
\textbf{72.9 $\pm$ 1.9\%} vs.\ 65.7\% on LIBERO-Plus Spatial ($+7.1$\,pp, CI $[-0.9, +15.2]$, $p{=}0.092$), and
\textbf{47.2 $\pm$ 1.6\%} vs.\ 43.6\% on LIBERO-Pro Spatial ($+3.5$\,pp, CI $[-6.0, +13.1]$, $p{=}0.508$).
Breaking down LIBERO-Pro Spatial reproduces the same habitual boundary seen on PEAR-27B: E1 improves on language
(78.3\% vs.\ 60.0\%) and object (78.3\% vs.\ 65.0\%) perturbations, matches on swap (43.1\% vs.\ 45.8\%), and
drops on structural task changes (8.9\% vs.\ 16.7\%). On LIBERO-Long (100 episodes), neither full reasoning 
(1.0\%) nor E1 (0.0\%) solves multi-subgoal tasks.

\paragraph{Stage-2 OPD-R-avg diagnostic.}
We also tested Stage-2 reverse-KL distillation on Neso-4B using 1{,}200 on-policy states from 149 E1 rollouts on
non-eval trials (0--14; 33.6\% from failed episodes), $K{=}4$ averaged full-reasoning teacher distributions
(100\% action-token alignment verified), and 1:1 E1 replay for a fixed 300 steps without dev-set checkpoint
selection. Unlike on PEAR-27B, OPD-R-avg degrades below E1 on Spatial (69.0\% vs.\ 80.0\%, $-11.0$\,pp,
$p{=}0.0006$), Plus-Spatial (55.2\% vs.\ 72.9\%, $-17.6$\,pp, $p{=}0.0001$), and Pro-Spatial (42.6\% vs.\ 47.2\%,
$-4.6$\,pp, $p{=}0.148$; while partially recovering on Pro-task from 8.9\% to 14.4\%), with matching decode
latency (0.17\,s/turn). Two factors explain this cleanly: (i) on Neso-4B, Stage-1 E1 (80.0\%) already surpasses
its full-reasoning teacher (71.0\%), so distilling back toward a weaker teacher pulls the habit down toward
teacher performance (69.0\% vs.\ 71.0\%); and (ii) running 300 steps (${\sim}4$ epochs on 1{,}200 states) without
dev-set selection induces mild over-distillation (2--4 episodes hitting the 250-turn cap per suite). Together,
these results confirm that Stage-1 habitual consolidation transfers cleanly across model scales and tool-call
interfaces, while Stage-2 on-policy distillation benefits habits specifically when the deliberative teacher
substantially outperforms the Stage-1 habit (as on PEAR-27B).

\begin{table}[h]
\centering
\caption{Neso-4B cross-backbone consolidation results on LIBERO-Spatial and corresponding OOD subsets
(full-denominator success rates, \%; habits averaged over 3 runs, full reasoning 1 run; $\Delta$ vs.\ full
reasoning with 95\% bootstrap CI).}
\label{tab:neso}
\footnotesize
\setlength{\tabcolsep}{3.5pt}
\snTablePad{8}
\resizebox{\ifdim\width>\linewidth\linewidth\else\width\fi}{!}{%
\begin{tabular}{lccccccc}
\toprule
\rowcolor{snHeader}
Model & Spatial (100) & $\Delta$ & Plus-Sp.\ (140) & $\Delta$ & Pro-Sp.\ (94) & Long (100) & Model / Decode (s) \\
\midrule
Full reasoning (Mode a) & 71.0 & -- & 65.7 & -- & 43.6 & \textbf{1.0} & 1.44 / 0.91 \\
Zero-reasoning base (b2) & 0.0 & $-71.0$ & -- & -- & -- & -- & 0.91 / 0.19 \\
\rowcolor{snFocus}
\textbf{Neso-4B E1} (Stage-1 SFT) & \textbf{80.0} & $+9.0$ {\scriptsize $[0.3,18.0]$} & \textbf{72.9} & $+7.1$ {\scriptsize $[-0.9,15.2]$} & \textbf{47.2} & 0.0 & \textbf{0.70 / 0.16} \\
Neso-4B OPD-R-avg (fixed 300) & 69.0 & $-2.0$ {\scriptsize $[-11.3,7.7]$} & 55.2 & $-10.5$ {\scriptsize $[-18.6,-2.1]$} & 42.6 & 0.0 & 1.07 / 0.17 \\
\bottomrule
\end{tabular}%
}
\end{table}

\clearpage
\section{Compute}
\label{app:compute}
\textbf{GPU hours.} The simulation runs reported in this paper used 2{,}953 H200 GPU-hours; with debugging, aborted, and
superseded runs, the total is 3{,}753 (real-robot training wall-clock times are reported separately in \cref{app:real}). The reported runs comprise practice with the deliberate mode on LIBERO,
LIBERO-Long, and RoboDojo (89), stage-1 training of all habits and baselines (98, of which E1 takes 12),
on-policy distillation (438: 264 to train the seven stage-2 models, 145 for development selection and reference
runs, and 29 to collect states, cache teacher outputs, and measure KL), the reconsolidation loop (190),
$\pi_{0.5}$-SFT and the official $\pi_{0.5}$ checkpoint (160), evaluation of habits and the deliberate mode
(1{,}140), escalation (683, counting the GPUs of both modes), and SPAR and Neso-4B (155). Exact replays in the
simulator run on CPUs.

\textbf{Time per episode.} Batch evaluation runs 8 to 16 sessions per GPU, which slows deliberate turns 4.6
times, so we estimate single-session time from token counts. A per-turn linear model of latency on token counts,
fit separately for habitual and deliberate turns on 1{,}415 single-session turns, predicts held-out episode times
with $R^2=0.997$ (mean absolute error 8.2\,s per episode), and its medians match direct measurement (163.7
against 162.9\,s per episode for the deliberate mode, 10.9 against 10.8\,s for the habit).

\end{document}